%% file: OFM.tex
\documentclass{article}

\usepackage{microtype}
\usepackage{graphicx}
\usepackage{subcaption}
\usepackage{booktabs}
\usepackage{array}
\usepackage{tabularx}
\usepackage{multirow}
\usepackage{xcolor}
\usepackage{colortbl}
\usepackage{adjustbox}
\definecolor{OFMConventional}{HTML}{E4EFF9}
\definecolor{OFMMetaBBO}{HTML}{FFF7DE}
\definecolor{OFMPretrained}{HTML}{E8F3E5}
\definecolor{OFMOursHeader}{HTML}{D6EAEB}
\definecolor{OFMOursBody}{RGB}{226,244,252}
\definecolor{OFMSummary}{HTML}{F5F6F7}
\definecolor{OFMRule}{HTML}{58616B}
\definecolor{OFMSectionGray}{RGB}{239,239,239}
\usepackage{hyperref}
\usepackage{xurl}
\usepackage[preprint]{icml2026}
\usepackage{amsmath}
\usepackage{amssymb}
\usepackage{mathtools}
\usepackage{amsthm}
\usepackage[capitalize,noabbrev]{cleveref}
\usepackage{utils}

\icmltitlerunning{OFM: A Foundation Model for Black-Box Optimization}

\begin{document}
\twocolumn[
\icmltitle{OFM: A Foundation Model for Black-Box Optimization}


\begin{icmlauthorlist}
    \icmlauthor{Yichen Li}{polyu}
    \icmlauthor{Zhiyao Zhang}{polyu}
    \icmlauthor{Jian Yao}{polyu}
    \icmlauthor{Xingyu Wu}{polyu}
    \icmlauthor{Kay Chen Tan}{polyu}
\end{icmlauthorlist}

\icmlaffiliation{polyu}{Department of Data Science and Artificial Intelligence,
The Hong Kong Polytechnic University, Hong Kong SAR, China}

\icmlkeywords{black-box optimization, foundation models, learning to optimize, autoregressive models, optimization trajectories, mixture of experts}
\vskip 0.3in
]

\printAffiliationsAndNotice{}
\begin{abstract}

Black-box optimization often relies on handcrafted heuristics, while learning-based optimizers seek to reduce this dependence by transferring search experience across problems. 
However, these optimizers fail to generalize reliably across problem classes.
Improving generalization calls for broader training experience and greater model capacity, yet existing architectures constrain efficient scaling. To address this limitation, we introduce the Optimization Foundation Model (OFM), a 0.5B-parameter optimizer. OFM combines population and temporal attention in a generation-causal architecture, enabling efficient parallel supervision across search steps. We pre-train OFM on 5M trajectories from 50K synthetic problems and refine it through reinforcement learning using objective feedback. OFM achieves the best average rank across synthetic benchmarks and real-world applications, with strong performance on high-dimensional benchmarks through coordinate grouping. Scaling experiments show consistent gains as model size and pre-training data increase.
These findings suggest that jointly scaling training experience and model capacity offers a promising way to learn a general-purpose optimizer.

\end{abstract}

\input{sections/introduction}
\input{sections/formulation}
\input{sections/methods}
\input{sections/experiments}

\input{sections/related_work}
\input{sections/conclusion}

\bibliography{OFM,intro_references,related_references,experiment_references}
\bibliographystyle{icml2026}

\newpage
\appendix
\onecolumn
\input{sections/model_training_details}
\input{sections/experience_construction}
\clearpage
\input{sections/experiment_details}
\clearpage
\input{sections/additional_results}

\end{document}

%% file: sections/introduction.tex
\section{Introduction}
\label{sec:introduction}

Black-box optimization seeks high-quality solutions using only
objective evaluations, with applications in scientific computing,
engineering design, and machine learning \citep{audet2022nomad,chen2022optformer}. 
To guide the search using these evaluations, conventional optimizers rely on handcrafted rules whose effectiveness varies across fitness landscapes, often requiring algorithm selection and configuration when applied to a new problem \citep{belkhir2017per,kerschke2019automated}.
Learning-based methods aim to reduce this burden by drawing on search experience from previous problems. 
One approach, pursued in meta-black-box optimization (MetaBBO), is to learn how to configure an optimizer by adjusting its exploration--exploitation balance \citep{ma2024gleet} or assembling it from a set of search operators \citep{designx2025}.
A more direct approach \citep{li2024pom,lange2024evotf,yao2026am}
is to pre-train the search rule itself, learning to generate candidate solutions.
These pre-trained models demonstrate that learned search strategies can transfer to new objectives, yet still lack
broad generalization across problem classes \cite{lange2024evotf,kudela2022critical}.
This gap raises a more fundamental question: \textit{can such initial transferability be developed into general-purpose optimization capabilities, enabling a single model to adapt its search effectively across diverse black-box problems?}

\begin{table}[t]
    \centering
    \caption{Training problems reported for each model.}
    \label{tab:training_problems}
    \small
    \begin{tabularx}{\columnwidth}{Xr}
        \toprule
        Model & Training problems \\
        \midrule
        EvoTF \citep{lange2024evotf}                   & 5 \\
        POM \citep{li2024pom}                          & 5 \\
        B2Opt \citep{li2025b2opt}                    & 3 \\
        EPOM \citep{han2025epom}                     & 5 \\
        OKAEM \citep{wang2026okaem} & 10 \\
        MetaDistill \citep{han2026metadistill}        & 5 \\
        \bottomrule
    \end{tabularx}
\end{table}

\begin{figure*}[t]
    \centering
    \includegraphics[width=\textwidth]{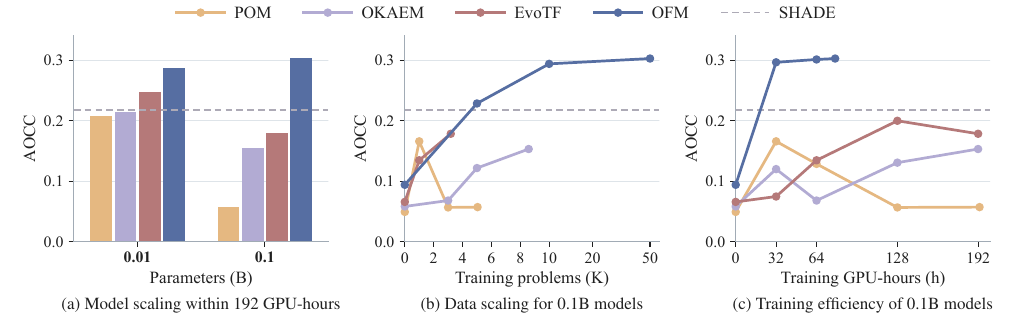}
    \caption{
Scaling behavior of OFM and representative pre-trained optimization models under
matched data and compute budgets. All models train on the same pool of
50,000 problems for at most one epoch, with a wall-clock limit
of 12 hours on 16 NVIDIA A800 GPUs (192 GPU-hours).
(a) Performance of the final checkpoint evaluated within 192 GPU-hours
for each model size. (b,~c) Performance of the 0.1B models versus
cumulative training problems and GPU-hours, respectively.
The vertical axis represents the equally weighted mean of
relative area over the convergence curve (AOCC; Appendix~\ref{app:relative_aocc}) across BBOB, CEC2020,
CEC2022, and CEC2026 (higher is better). Dashed lines denote the
performance of SHADE \citep{tanabe2013shade}.}
    \label{fig:intro_training_scaling}
\end{figure*}

Realizing such capabilities requires learning how effective search behavior varies across fitness landscapes and stages of optimization.
Yet existing pre-trained models have limited exposure to this diversity: representative methods among them, such as POM \citep{li2024pom}, OKAEM \citep{wang2026okaem}, and EvoTF \citep{lange2024evotf}, report only 5, 10, and 5 training problems, respectively (Table~\ref{tab:training_problems}).
Such narrow coverage restricts training to only a few landscape structures, motivating a much broader problem set to provide diverse search trajectories.
At the same time, expanding problem diversity alone is insufficient, as internalizing these varied search strategies within a single optimizer also demands greater representational capacity.
Developing a general-purpose black-box optimizer therefore calls for jointly scaling pre-training data and model size.

A natural approach is to scale up existing pre-trained optimization models and train them on more problems. However, their search formulations and training procedures may constrain the benefits of scaling.
For example, POM and OKAEM primarily operate on the current population without explicitly tracking individual search histories, making it difficult to exploit cross-generation feedback to guide successive updates.
Conversely, EvoTF incorporates population history but draws each generation from a single Gaussian, limiting its ability to concentrate samples in several well-separated promising regions at once.
Since these limitations stem from the search formulation itself, they remain unchanged when the models are enlarged.
Computational costs also arise either from interleaving learning with
sequential search and objective evaluation \citep{li2024pom} or from
coordinate-level neural processing, such as dense cross-coordinate
attention \citep{wang2026okaem} and per-coordinate temporal processing \citep{lange2024evotf}, constraining training throughput as model capacity grows.
Under a 192 GPU-hour training budget, scaling these methods from 0.01B to 0.1B parameters reduces aggregate optimization performance (Figure~\ref{fig:intro_training_scaling}(a)). At the 0.1B setting, training gains are inconsistent, with OKAEM and EvoTF processing fewer than 10K problems (Figure~\ref{fig:intro_training_scaling}(b--c)). These findings motivate a scalable architecture that jointly models population interactions and individual search histories.

To address these challenges, we introduce the Optimization Foundation Model (OFM), a decoder-only mixture-of-experts (MoE) optimizer with 0.5B total parameters.
Inspired by autoregressive pre-training in large language models, OFM treats each generation as an autoregressive step and represents each complete solution as a continuous token.
The decoder combines population attention within each generation with causal temporal attention along individual trajectories, predicting a Gaussian displacement distribution for each parent and sampling candidate updates in parallel.
MoE layers further expand model capacity while activating only a subset of experts per token.
This generation-causal formulation enables parallel supervision across multiple search decisions along a recorded trajectory in a single forward pass, without online objective evaluations.
To expose OFM to diverse search conditions, we generate 5M trajectories on 50K synthetic problems, with problem--teacher pairs selected for broad landscape coverage and demonstration quality, and pre-train OFM by maximizing the likelihood of accepted teacher displacements.
We then refine the learned policy through reinforcement learning (RL) on self-generated search trajectories, rewarding improvements in the best objective value over multiple generations.

Across synthetic benchmarks and real-world applications, OFM achieves the best average rank on BBOB \citep{hansen2021coco}, CEC2020 \citep{yue2019cec2020}, CEC2022 \citep{kumar2021cec2022}, and CEC2026 \citep{ban2025cec2026}, as well as on Brax continuous control \citep{freeman2021brax} and UAV path planning \citep{shehadeh2025uav}.
It retains this lead on high-dimensional BBOB and CEC2013-LSGO \citep{li2013cec2013lsgo} via coordinate grouping, and exhibits consistent gains as model capacity and pre-training data scale.
Our main contributions are as follows:

\begin{enumerate}
    \item We introduce OFM, a generation-causal optimization model that jointly captures population interactions and individual search histories. Its architecture supports parallel trajectory supervision and expands model capacity through sparse expert computation, enabling efficient large-scale pre-training.

    \item We develop a synthetic data generator and a two-stage training procedure, using accepted search displacements from problem-adapted optimizers for pre-training and feedback from OFM’s own multi-generation search for RL. 
    
    \item We show that OFM achieves the best average rank across diverse synthetic benchmarks and application tasks, while extending effectively to high-dimensional optimization via coordinate grouping.

    \item We characterize the scaling behavior of pre-trained optimizers across model capacity and problem diversity, showing consistent gains for OFM where existing architectures struggle to scale. These findings establish joint model and data scaling as a practical route toward general-purpose black-box optimizers.
\end{enumerate}

%% file: sections/formulation.tex
\section{Problem Formulation}
\label{sec:formulation}

We formulate black-box optimization as population autoregression with
objective feedback. At each generation, OFM proposes candidate updates
conditioned on the observed search history. Objective evaluation and
selection then produce the next population state, which provides
feedback for subsequent predictions.

\subsection{Search History as Context}
\label{sec:search-history-as-context}

We consider deterministic black-box minimization over a bounded
continuous domain:
\begin{equation}
\min_{\mathbf{x}\in\Omega} f(\mathbf{x}),\qquad
\Omega=[\mathbf{l},\mathbf{u}]\subset\mathbb{R}^{D},
\label{eq:problem}
\end{equation}
where $D$ is the problem dimension and $\mathbf{l},\mathbf{u}\in\mathbb{R}^{D}$
denote the coordinate-wise lower and upper bounds. The optimizer accesses
$f$ only through objective evaluations. At generation $t$, the
population state consists of $N$ candidate solutions and their objective
values:
\begin{equation}
\begin{aligned}
\mathcal{S}_t &= (X_t,\mathbf{y}_t),\\
X_t &= [\mathbf{x}_{t,1},\ldots,\mathbf{x}_{t,N}]^{\top}\in\mathbb{R}^{N\times D},\\
\mathbf{y}_t &= [y_{t,1},\ldots,y_{t,N}]^{\top}\in\mathbb{R}^{N},\qquad
y_{t,i} = f(\mathbf{x}_{t,i}),
\end{aligned}
\label{eq:state}
\end{equation}
for $i\in\{1,\ldots,N\}$. At step $t$, the model conditions on the
sequence of observed population states
\begin{equation}
\mathcal{H}_t = (\mathcal{S}_s,\ldots,\mathcal{S}_t),\qquad 0\leq s\leq t,
\label{eq:history}
\end{equation}
where $s$ is the starting generation of the supplied context ($s=0$ when
conditioning on the full trajectory from initialization, and $s\geq 0$
when training on trajectory suffixes or bounded windows). Together,
$\mathcal{H}_t$ captures both the current population and its evolution under previous updates.
OFM adapts its search behavior through the evolving context, while its
parameters remain fixed at deployment.

\subsection{Population Autoregression with Objective Feedback}
\label{sec:population-autoregression-with-objective-feedback}

An optimization trajectory has two axes: individuals within a population
and successive generations. We represent each complete solution,
together with its objective feedback, as a continuous token and treat
each generation as one autoregressive step. The policy uses interactions
within observed populations and individual histories across generations
to propose all candidate updates in parallel. Successive generations
remain causally linked through objective evaluation and selection.

Given the observed history, the policy \(\pi_{\theta}\) defines a
distribution over population displacements:
\begin{equation}
\widehat{\Delta}_t\sim\pi_{\theta}(\cdot\mid\mathcal{H}_t),\qquad
\widehat{\Delta}_t\in\mathbb{R}^{N\times D}.
\label{eq:policy}
\end{equation}
Each row of \(\widehat{\Delta}_t\) specifies a proposed displacement
for the corresponding individual in \(X_t\). 
Boundary repair, objective evaluation, and selection transform these
proposals into the next population state:
\begin{equation}
\begin{aligned}
\widehat{X}_t &= \mathcal{R}_\Omega\!\left(X_t+\widehat{\Delta}_t;\,X_t\right),\\
\widehat{y}_{t,i} &= f(\widehat{\mathbf{x}}_{t,i}),\qquad i\in\{1,\ldots,N\},\\
\widehat{\mathcal{S}}_t &= (\widehat{X}_t,\widehat{\mathbf{y}}_t),\\
\mathcal{S}_{t+1} &= \mathcal{U}(\mathcal{S}_t,\widehat{\mathcal{S}}_t).
\end{aligned}
\label{eq:feedback}
\end{equation}
Here, \(\mathcal{R}_{\Omega}\) repairs infeasible coordinates using
\(X_t\) as the parent reference. The operator \(\mathcal{U}\) performs
one-to-one greedy selection: each parent is replaced by its evaluated
candidate if \(\widehat{y}_{t,i}\leq y_{t,i}\), and is retained otherwise.
The selected state \(\mathcal{S}_{t+1}\) is then appended to the history
for the next prediction. Autoregression thus proceeds over evaluated
population states, with objective feedback incorporated through each
selection step. The next section describes the policy architecture and
its training through teacher demonstrations and the policy's own
search interactions.

%% file: sections/methods.tex
\section{Method}
\label{sec:building}

\begin{figure*}[t]
    \centering
    \includegraphics[width=\textwidth]{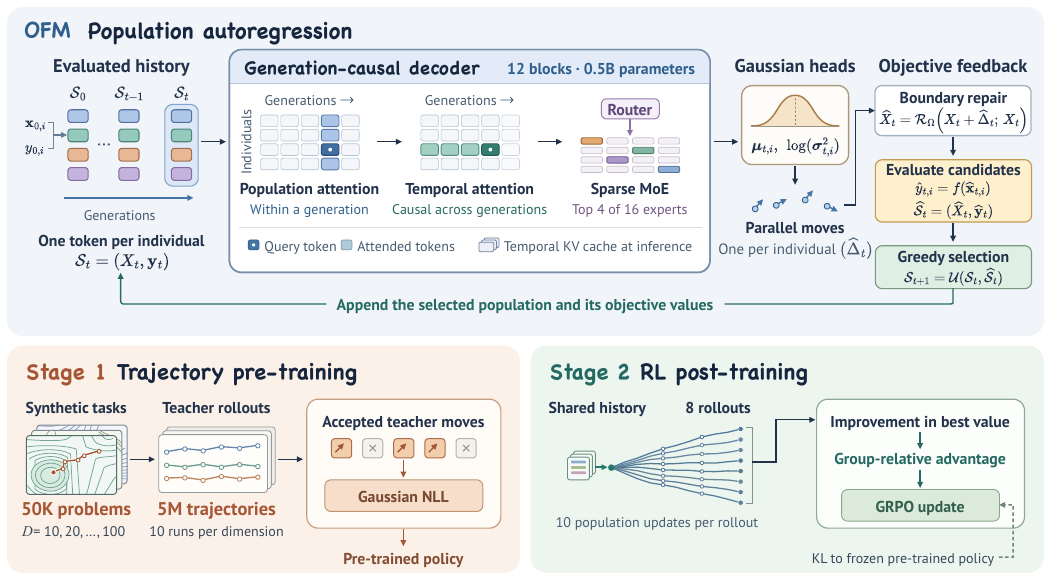}
    \caption{
        \textbf{Overview of OFM.}
        \textbf{Top:} The model uses population attention, causal temporal
        attention, and sparse MoE layers to generate population
        displacements conditioned on the observed history.
        Candidates are repaired, evaluated, and selected against their
        parents, and the resulting state is appended to the history.
        \textbf{Bottom left:} Trajectory pre-training minimizes the Gaussian negative
        log-likelihood of accepted teacher displacements conditioned on
        recorded histories.
        \textbf{Bottom right:} RL post-training compares $J$ rollouts from a shared history, standardizes their rewards,
        and updates the policy using GRPO with a frozen pre-trained
        reference for KL regularization.
    }
    \label{fig:ofm_overview}
\end{figure*}

Building on the formulation in Section~\ref{sec:formulation}, we instantiate $\pi_\theta$
with a generation-causal decoder-only architecture, pre-train it on
a large-scale trajectory corpus, and
refine it through reinforcement learning using objective feedback
from its own searches. Figure~\ref{fig:ofm_overview} summarizes the
model architecture and two-stage training procedure.

\subsection{Model Architecture}
\label{sec:architecture}

To model population structure and its evolution across generations,
we combine population-aware tokenization with generation-causal axial
attention in a decoder-only backbone. Sparse MoE layers
expand the capacity of token-wise transformations, while continuous
output heads parameterize a distribution over population-relative
displacements. The architecture supports parallel supervision
on recorded trajectories and incremental decoding during search.

\textbf{Population-aware tokenization.}
We encode each solution as one token, combining its geometry
and relative quality. To provide a coordinate system across
problems, we map each coordinate from its domain bounds to $[-1,1]$,
obtaining the normalized position $\bar{\mathbf x}_{t,i}$.
Clipped population-standardized coordinates $\mathbf q_{t,i}$ and shared
features $\mathbf g_t$ describe the local search configuration, with
$\mathbf g_t$ encoding the population center and logarithmic coordinate
scales. To complement geometry with objective feedback, we use
$[r_{t,i};\zeta_{t,i}]$, where $r_{t,i}$ is the fraction of
individuals with strictly better values and $\zeta_{t,i}$ is a clipped
within-population z-score. Coordinate features are padded to a fixed
width, with $\mathbf m$ identifying valid dimensions. Five independent
embedding branches produce the token representation:
\begin{equation}
\begin{aligned}
\mathbf h^{(0)}_{t,i}
={}&E_x(\bar{\mathbf x}_{t,i})+E_q(\mathbf q_{t,i})
   +E_g(\mathbf g_t)\\
 &+E_d(\mathbf m)+E_f([r_{t,i};\zeta_{t,i}]).
\end{aligned}
\label{eq:ofm_token_embedding_main}
\end{equation}
All features depend only on the corresponding population state, fixed
domain bounds, and dimension mask; appending generations therefore
leaves earlier inputs unchanged.

\textbf{Generation-causal decoding.}
The embedded history forms a two-dimensional context indexed by
generation and individual. We impose causality along the generation
axis so that each prediction depends only on the current and preceding
states. Within each generation, we allow bidirectional attention because
the entire population and its objective values are already observed.
To model these dependencies efficiently, we factor self-attention into
population and temporal axes \citep{ho2019axial}.
Population attention first contextualizes each individual with its peers;
temporal attention then operates causally along its history using these
contextualized representations. Individual slots retain parent--child
correspondence across generations and are not reordered by objective
value. Consequently, temporal attention can use both an individual's
evolution and the population context in which it occurred.
For $T$ generations and $N$ individuals, this factorization reduces
the number of attention scores from $O(T^2N^2)$ to
$O(TN^2+NT^2)$. Causal masking also supports parallel supervision
across recorded generations.

\textbf{Scaling capacity with sparse experts.}
While axial attention controls the cost of contextual interactions,
increasing model capacity also requires scaling the transformations
applied to individual representations. To expand this capacity through
conditional computation, we place a sparse MoE layer after the two attention sublayers in each decoder block
\citep{fedus2022switch}. A learned router selects a subset of feed-forward experts for each
token and combines their outputs with normalized weights. This allows the expert bank to grow without
evaluating every expert for every individual. Routing is determined
separately at each token and layer, allowing expert selection to vary
with the contextualized representation. OFM uses $16$ experts per decoder block, with $4$ active
per token, and contains $0.5$B total parameters.

\textbf{Continuous displacement decoding.}
To adapt step sizes to the current search scale, we decode displacements
in population-relative coordinates. Two output heads predict each
individual's relative mean $\boldsymbol\mu_{t,i}$ and bounded log variance
$\log(\boldsymbol\sigma_{t,i}^{2})$. We sample a displacement in normalized
domain coordinates as
\begin{equation}
\begin{aligned}
\bar{\boldsymbol\delta}_{t,i}
  &=\mathbf{s}_t\odot
    \bigl(\boldsymbol\mu_{t,i}
      +\boldsymbol\sigma_{t,i}\odot\boldsymbol\epsilon_{t,i}\bigr),\\
\boldsymbol\epsilon_{t,i}
  &\sim\mathcal{N}(\mathbf{0}, I_D),
\end{aligned}
\label{eq:sample}
\end{equation}
where $\mathbf s_t$ is the coordinate-wise population scale and $\odot$
denotes element-wise multiplication. The same relative move therefore
corresponds to different spatial step sizes as population dispersion
changes. Sampling noise is independent across individuals and
coordinates, while the distribution parameters depend on the shared
history. After mapping displacements to the original domain, we
repair and evaluate the candidates and apply selection as
in Section~\ref{sec:population-autoregression-with-objective-feedback}.

To avoid re-encoding previous generations, we cache temporal keys and
values during search with fixed parameters. The state-dependent features,
stable individual slots, and causal attention preserve historical
representations as generations are appended to the same history, so
only the newly observed generation is encoded.
Appendix~\ref{app:architecture_details} provides the architecture and
inference details.

\subsection{Corpus Construction}
\label{sec:data}

Learning transferable search strategies requires a training corpus
that combines diverse optimization problems with effective search
demonstrations. To this end, we construct the corpus through
compositional problem generation, problem-specific teacher
configuration search, and coverage-aware selection of qualified
problem--teacher pairs.

\textbf{Compositional problem generation.}
To expose OFM to varied landscape structures, we recursively compose
function kernels and analytic expressions, with coordinate transformations
varying geometry and variable interactions. We calibrate component outputs
to prevent individual components from dominating solely because of their
numerical scale, then freeze the calibration and transformations before
optimization. Distinct expressions can still induce similar search
conditions, so we use landscape descriptors to screen out degenerate
and near-duplicate problems.

\textbf{Problem-specific teacher search.}
To obtain demonstrations adapted to each problem and compatible with
OFM's state and action interface, we search over configurations of a
common teacher family. Teachers use relative solution quality, population
geometry, and motion history to propose Gaussian displacements under the
same repair-and-selection protocol as OFM. We evaluate and refine candidate configurations across multiple
dimensions, then select one configuration per problem through
validation on independent random seeds. The selected configuration
is shared across dimensions and undergoes a separate qualification
evaluation to determine its eligibility for corpus inclusion.

\textbf{Coverage-aware trajectory collection.}
Teacher qualification assesses demonstration quality for individual
pairs, while corpus selection controls how pairs are distributed.
To reduce concentration on similar search conditions, we select $50$K
pairs from the qualified pool using greedy farthest-point selection,
with distances defined by descriptors of landscape behavior, expression
structure, and teacher parameters. Ten independent runs per problem
at each dimension in $\{10,20,\ldots,100\}$ yield $5$M trajectories.
We record selected populations, objective values, acceptance indicators,
and accepted displacements after boundary repair, enabling pre-training
without further objective evaluations.
Appendix~\ref{app:experience_construction} provides the complete construction protocol.

\subsection{Pre-training}
\label{sec:pretraining}

We pre-train OFM on the collected trajectories to predict accepted
teacher displacements from recorded histories. The training procedure
combines random-suffix conditioning, accepted-transition supervision,
and regularization of the sparse decoder.

\textbf{Random-suffix conditioning.}
We train OFM to continue optimization from the history it is
given, rather than assuming that every context begins at initialization.
Training only on complete trajectories would couple short contexts to
early optimization stages. To expose the model to varying context
lengths at different search stages, we sample a starting generation
$s \in \{0,\ldots,G-1\}$ and retain the trajectory suffix.
At generation $t$, the model conditions on
$\mathcal H_t=(S_s,\ldots,S_t)$, with temporal positions measured from
the beginning of the suffix. Generation-causal attention enables
parallel supervision of all transitions within the suffix using
recorded states, without additional objective evaluations.

\textbf{Accepted-transition supervision.}
Under greedy selection, rejected proposals leave the corresponding
individuals unchanged. Treating all observed transitions as displacement
targets would therefore introduce zero-displacement targets arising
from rejection. We instead retain the entire population as context
and supervise only accepted displacements after boundary repair.
To align the training targets with the decoder's action representation,
we express accepted displacements in population-relative coordinates:
\begin{equation}
\boldsymbol\xi_{t,i}
=\bar{\boldsymbol\delta}^{\mathrm{acc}}_{t,i}\oslash\mathbf s_t,
\end{equation}
where $\bar{\boldsymbol\delta}^{\mathrm{acc}}_{t,i}$ denotes the accepted
displacement in normalized domain coordinates, $\mathbf s_t$ is the
parent population scale, and $\oslash$ denotes element-wise division.
Let $\mathcal A$ index the valid scalar coordinates of accepted
displacements in a training batch, and $p_{\theta,k}$ denote the history-conditioned Gaussian density. We minimize the
Gaussian negative log-likelihood:
\begin{equation}
\mathcal L_{\mathrm{NLL}}(\theta)
=-\frac{1}{\max\{1,|\mathcal A|\}}
 \sum_{k\in\mathcal A}\log p_{\theta,k}(\xi_k).
\label{eq:ofm_nll_main}
\end{equation}
To encourage balanced expert utilization and stabilize router training,
we additionally incorporate load-balancing and router $z$-loss
regularization \citep{lepikhin2020gshard,zoph2022stmoe}.
Appendix~\ref{app:pretraining_details} provides the complete training
objective and optimization settings.

\subsection{Post-training}
\label{sec:rl}

Pre-training fits teacher moves on recorded histories, while OFM's own
decisions determine the states and feedback encountered during search.
To refine the policy using these interactions, we perform reinforcement
learning (RL) with an adaptation of group relative policy optimization
(GRPO) \citep{shao2024deepseekmath} for continuous population actions.

\textbf{Group-relative advantage.}
To compare search progress from the same starting conditions, we sample
$J$ independent rollouts from a shared history for each synthetic task
$q$. Each rollout performs $H$ population updates. Let $u_q$ denote the
best objective value at the shared starting state and $v_{qb}$ the
terminal best objective value of rollout $b \in \{1,\ldots,J\}$.
We define the rollout reward as
\begin{equation}
R_{qb}=\frac{u_q-v_{qb}}{c_q},
\label{eq:ofm_branch_reward}
\end{equation}
where $c_q>0$ is a normalization scale computed from observed objective
values and shared across rollouts within each group. We standardize
rewards within each group to obtain the group-relative advantage $\widehat A_{qb}$, setting
advantages to zero when reward variation is numerically negligible.
All decisions within a rollout share the same advantage, so the
policy update reflects its progress relative to alternative
continuations from the same history.

\textbf{Policy optimization.}
Each freshly collected batch of rollouts is used for a single optimizer
step. Let $\widetilde\pi_\theta$ denote the joint Gaussian density of the
population action $\mathbf V_{qbt}$ in relative coordinates before
boundary repair, conditioned on $\mathcal H_{qbt}$. All sampled
proposals contribute, including those subsequently rejected by
selection. Under this update protocol, the local objective is
\begin{equation}
\begin{aligned}
\mathcal L_{\mathrm{RL}}^{\mathrm{loc}}(\theta)
={}&-\big\langle\widehat A_{qb}
  \log\widetilde\pi_\theta
  (\mathbf V_{qbt}\mid\mathcal H_{qbt})\big\rangle\\
&+\beta\big\langle
  D_{\mathrm{KL}}(\widetilde\pi_\theta\|
  \widetilde\pi_{\mathrm{ref}})\big\rangle
  +\mathcal L_{\mathrm{route}}^{\mathrm{RL}}.
\end{aligned}
\label{eq:ofm_rl_local}
\end{equation}
The averages are over tasks, rollouts, and decisions. The KL term
penalizes deviation from the frozen pre-trained reference, with both
policies evaluated on the same histories, while
$\mathcal L_{\mathrm{route}}^{\mathrm{RL}}$ regularizes expert routing.
We continue each task from the recent history of a uniformly selected
rollout, exposing the policy to subsequent search stages.
Appendix~\ref{app:rl_details} provides further details on the RL
objective and training procedure.

%% file: sections/experiments.tex
\section{Experiments}
\label{sec:experiments}

We evaluate OFM on synthetic functions, UAV path planning, and continuous
control. We also examine how search performance changes with model size,
the number of pre-training problems, and RL post-training.

\subsection{Experimental Setup}
\label{sec:experimental_setup}

\textbf{Baselines.} We compare OFM with 17 baselines across three
groups discussed in Section~\ref{sec:related-work}.
\emph{Conventional optimizers} include SHADE \citep{tanabe2013shade},
JADE \citep{zhang2009jade}, SAHLPSO \citep{tao2021sahlpso},
SaDE \citep{qin2009sade}, and jDE \citep{brest2006jde}.
\emph{MetaBBO methods} include GLEET \citep{ma2024gleet},
RLDE-AFL \citep{guo2025rldeafl}, DesignX \citep{designx2025},
LGA \citep{lange2023lga}, LDE \citep{sun2021lde},
RLEPSO \citep{yin2022rlepso}, RLDAS \citep{guo2024rldas}, and
ABOM \citep{wang2026abom}.
\emph{Pre-trained optimization models} include POM \citep{li2024pom},
B2Opt \citep{li2025b2opt}, EvoTF \citep{lange2024evotf}, and
MetaDistill \citep{han2026metadistill}.
Appendix~\ref{app:baseline_descriptions} summarizes baselines and evaluation configurations.

\textbf{Benchmarks.} We evaluate BBOB \citep{hansen2021coco} at
\(D\in\{10,30,50,70,100\}\), CEC2020 \citep{yue2019cec2020} and
CEC2022 \citep{kumar2021cec2022} at \(D=20\), and
CEC2026 \citep{ban2025cec2026} at \(D=30\). For applications, we optimize
UAV paths on 14 terrains \citep{shehadeh2025uav}\footnote{\url{https://github.com/MetaEvo/MetaBox/tree/v2.0.0/src/environment/problem/SOO/UAV}}
and neural policy parameters on nine simulated continuous control tasks
\citep{freeman2021brax}\footnote{\url{https://github.com/google/brax}}. Appendix~\ref{app:benchmark_settings} describes the benchmark suites and application tasks.

\input{tables/experiments_main}

\textbf{Evaluation protocol.} We perform 20 independent runs per configuration,
with budgets of 10,000 function evaluations (FEs) for BBOB and CEC and 2,000
candidate evaluations for UAV and continuous control. The initial population
size is 100, and all evaluations, including initialization, count toward the
budget. Methods are ranked within each configuration by their 20-run mean
performance (lower objectives or higher test returns are better), with
configurations weighted equally within each suite, and $+ / - / =$ reports
OFM's pairwise wins, losses, and ties against each baseline. Detailed tables in Appendix~\ref{app:additional_results} report the mean and sample standard deviation over runs.

\subsection{Performance on Synthetic Benchmarks}
\label{sec:synthetic_results}

\textbf{BBOB and dimensional scaling.}
OFM achieves the best average rank across all five BBOB dimensions
(Table~\ref{tab:main_comparison}), with its lead widening substantially as dimensionality increases. At $D = 10$, OFM attains an average rank of 5.04 ahead
of JADE (5.42) and RLDAS (5.50), obtaining lower mean final objectives than
JADE on 14 of the 24 functions. As dimensionality increases to
$D = 30, 50, 70,$ and $100$, OFM's average rank improves to 2.96, 2.08, 2.17,
and 2.04, nearly halving the average rank of the strongest baseline at
$D = 100$ (SHADE at 3.83 and JADE at 3.96). Across all 18 methods, the number
of functions on which OFM achieves the lowest overall mean objective rises
from 8 of 24 at $D = 10$ to 15, 18, 18, and 19 of 24 at
$D = 30, 50, 70,$ and $100$
(Tables~\ref{tab:bbob_detail}--\ref{tab:bbob_d100_detail}). Notably,
conventional adaptive differential evolution methods (JADE, SHADE, and SaDE)
remain stronger than every prior MetaBBO and pre-trained baseline at
$D \ge 30$: MetaBBO policies that are competitive at $D = 10$ (such as RLDAS
at 5.50 and DesignX at 6.46) degrade at $D \ge 30$, while prior pre-trained
models rank between 7.83 and 16.21. OFM is the only learning-based optimizer
to surpass adaptive DE baselines across all five dimensions, outperforming
the leading baseline on 19, 21, 21, and 23 functions at
$D = 30, 50, 70,$ and $100$, respectively.

\textbf{Landscape behavior.}
Per-function comparisons across BBOB function groups
(Tables~\ref{tab:bbob_detail}--\ref{tab:bbob_d100_detail}) clarify where
joint population and temporal modeling yields the largest gains. On curved
valleys and ill-conditioned non-separable functions, including Attractive
Sector (F6), original and rotated Rosenbrock (F8, F9), rotated Ellipsoidal
(F10), Bent Cigar (F12), Sharp Ridge (F13), and Different Powers (F14), OFM
ranks first at every dimension $D \ge 30$, often by orders of magnitude. On
Bent Cigar (F12, condition number $10^6$) at $D = 100$, for instance, OFM
reaches a mean objective of $1.33 \times 10^4$, compared with
$1.06 \times 10^7$ for SHADE and $2.11 \times 10^8$ for POM. Whereas
memoryless population operators stall along narrow anisotropic ridges, causal
temporal attention enables OFM to accumulate directional and coordinate-scale
cues along individual trajectories without maintaining an explicit
$\mathcal{O}(D^2)$ covariance matrix. OFM leads across structured
multimodal landscapes at $D \ge 30$ (such as F15, F17, F18, F20, and F24),
while on weakly structured, locally rugged landscapes without a global funnel
(such as Katsuura F23), performance differences narrow and exploratory
genetic operators hold a modest edge.

\textbf{CEC benchmark suites.}
OFM also achieves the best average rank across CEC2020 ($D = 20$), CEC2022
($D = 20$), and CEC2026 ($D = 30$), which emphasize shifted-rotated hybrid
functions and multi-basin composition landscapes: 3.10 on CEC2020, 3.08 on
CEC2022, and 1.79 on CEC2026
(Tables~\ref{tab:cec_detail}--\ref{tab:cec2026_d30_detail}). Against JADE,
OFM obtains lower mean objectives on 6 of 10, 10 of 12, and 26 of 29
functions, respectively. Its lead is most pronounced on the 29-function
CEC2026 suite, where OFM achieves the lowest overall mean objective among all
18 methods on 18 of 29 functions and outperforms SHADE and all four
pre-trained baselines on every function ($29/0/0$). Although online-adapting
ABOM narrows the gap on CEC suites (ranking 4.58--5.14) by updating operator
parameters during the target search, OFM 
outperforms ABOM on all three suites ($8/2/0$, $8/4/0$, and $24/5/0$) purely
through in-context history conditioning.

\subsection{Transfer to Application Tasks}
\label{sec:uav_results}

We deploy OFM to UAV path planning and
simulated continuous control under a 2,000-evaluation budget. Comparing synthetic and application columns in
Table~\ref{tab:main_comparison} reveals a clear regime trade-off among
existing methods: conventional adaptive DEs (JADE, SHADE, and SaDE) excel on
10,000-FE analytical benchmarks but drop to ranks 8.56--9.78 under the
2,000-FE budget of continuous control, as their gradual parameter adaptation
requires longer horizons. Conversely, learning-based methods such as POM,
RLEPSO, and GLEET perform strongly on 2,000-FE control tasks (ranks
3.11--3.67) yet trail conventional DEs substantially on synthetic benchmarks.
OFM bridges both regimes with a single set of fixed parameters.

\textbf{UAV path planning.}
On 30-dimensional 3D waypoint planning across 14 terrain instances, OFM ties
with POM for the best overall average rank of 5.07, ahead of SHADE and JADE
(both 5.93), GLEET (7.07), SaDE (7.14), and DesignX (7.14). In head-to-head
comparisons, OFM achieves lower mean path costs than POM on 9 of the 14
terrains ($9/5/0$) and outperforms each of the 17 baselines on at least eight
terrains, including $14/0/0$ against RLDAS and $13/1/0$ against B2Opt
(Table~\ref{tab:uav_detail}). OFM attains the lowest mean cost among all 18
optimizers on four terrains (Terrains 5, 25, 31, and 49) with small
run-to-run variance, while exploratory DE variants and POM remain competitive
on heavily obstructed multi-corridor terrains.

\textbf{Continuous control.}
On nine Brax locomotion and manipulation tasks ($D \in [25, 100]$), we
evaluate the neural controllers selected by each optimizer on 100 held-out
test seeds to measure generalization return (Table~\ref{tab:control_detail}).
OFM achieves the best average rank of 1.89, outperforming RLEPSO (3.11), POM
(3.44), and GLEET (3.67). Pairwise, OFM wins all nine tasks ($9/0/0$) against
13 of the 17 baselines, including every conventional optimizer, while leading
RLEPSO and GLEET by $8/1/0$ and POM and MetaDistill by $6/3/0$. OFM achieves
the highest mean test return on five tasks (\emph{Inverted Pendulum},
\emph{Swimmer}, \emph{Hopper}, \emph{HalfCheetah}, and \emph{Walker2D}) and
ranks in the top three on all nine. Gains are noticeable on
higher-dimensional locomotion: OFM leads 78-dimensional \emph{HalfCheetah}
($4.51 \times 10^3$) and \emph{Walker2D} ($9.56 \times 10^2$ versus
$7.60 \times 10^2$ for second-place RLEPSO), while on 80-dimensional
\emph{Ant}, pre-trained optimizers (MetaDistill, POM, and OFM) are the only
methods to discover positive-return policies within 2,000 evaluations.

\input{tables/experiments_highdim_main}

\subsection{Scaling to Higher Dimensions}
\label{sec:highdim_results}

To extend search beyond 100 dimensions, we randomly partition the decision
variables into groups of at most 100 at each cycle and optimize each group in
turn with the same frozen OFM checkpoint (Appendix~\ref{app:highdim_ofm}). We
compare this procedure with 16 baselines
(Appendix~\ref{app:baseline_descriptions}) across 72 BBOB
function--dimension configurations ($D \in \{500, 1000, 5000\}$) and 15
CEC2013-LSGO functions \citep{li2013cec2013lsgo}, using 20 runs per
configuration and $100D$ FEs per run. Across all 87 high-dimensional
configurations, OFM achieves the lowest mean final objective on 60
configurations (69.0\%) and an equally weighted average rank of 2.07, more
than halving the 5.07 rank shared by MRPSO and LDE, the two strongest
baselines overall.

On high-dimensional BBOB, OFM ranks first at 500, 1,000, and 5,000 dimensions
with average ranks of 1.79, 1.62, and 2.00, respectively
(Table~\ref{tab:highdim_comparison}). It outperforms MRPSO on all 24
functions at both 500 and 1,000 dimensions ($24/0/0$), and at 5,000
dimensions it surpasses the top-ranked baseline LSMDE (5.17) on 19 of 24
functions while maintaining large margins on ill-conditioned valleys such as
Rosenbrock (F8) and Bent Cigar (F12). Interaction-probing coevolutionary
baselines (MDG and CBCCO) expend substantial portions of the $100D$ budget
identifying variable couplings, whereas periodic random regrouping devotes
all evaluations directly to search. Consequently, on CEC2013-LSGO, OFM also
achieves the best average rank of 3.33 ahead of SL-PSO-GS (4.47) and LDE
(4.67), obtaining the lowest mean objective on 7 of 15 functions, including
both 905-dimensional overlapping-subcomponent benchmarks (F13, F14) and the
fully non-separable F15
(Tables~\ref{tab:highdim_bbob_d500}--\ref{tab:highdim_cec2013}).

\begin{figure*}[!t]
    \centering
    \includegraphics[width=.9\textwidth]{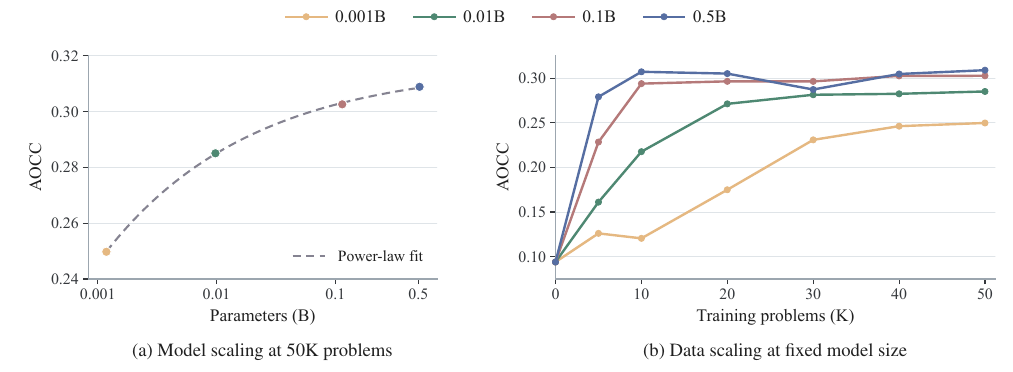}
    \caption{Effect of model size and pre-training data on OFM search
    performance. (a) Four model sizes pre-trained on the same 50,000
    problems. The dashed line is a power-law fit to the four measured
    points. (b) Varying the number of pre-training problems at each fixed
    model size. The vertical axis in both panels shows the equally weighted
    mean of relative AOCC across BBOB, CEC2020, CEC2022, and CEC2026.
    Higher values indicate better search performance.}
    \label{fig:scaling}
\end{figure*}

\subsection{Effect of RL Post-training}
\label{sec:rl_ablation}

We compare OFM with its pre-trained counterpart across all suites
(Table~\ref{tab:posttraining}). RL post-training lowers the mean final
objective on 131 of 171 synthetic configurations (76.6\%), improving 18 of 24
BBOB functions at each of $D = 10, 30, 50, 70$ and 19 of 24 at $D = 100$ (with
13 functions improving across all five dimensions), alongside 9 of 10
functions on CEC2020, 8 of 12 on CEC2022, and 23 of 29 on CEC2026.

Examining per-function magnitudes
(Tables~\ref{tab:version_comparison_applications}--\ref{tab:version_comparison_cec})
shows that RL refinement is most impactful on ill-conditioned and long-horizon landscapes where single-step imitation errors otherwise compound across generations: at $D = 100$ on BBOB, post-training lowers the mean final objective from $2.16 \times 10^3$ to $4.49 \times 10^2$ on Rosenbrock (F8) and from $2.21 \times 10^5$ to $1.33 \times 10^4$ on Bent Cigar (F12), while reducing the optimality gap by more than $3\times$ on several hybrid and composition functions in CEC2026 (such as F11, F13, F17, and F29). Crucially, although RL
post-training is conducted solely on synthetic tasks, its gains transfer
directly to continuous control, improving mean test returns on seven of nine
Brax tasks (lifting \emph{Inverted Double Pendulum} from 1,220 to 1,606 and
\emph{Ant} from 2.67 to 15.20) while preserving overall performance on UAV
path planning ($7/7/0$), indicating that multi-generation feedback refines
search behavior without overfitting to synthetic objectives.

\input{tables/experiments_posttraining}

\subsection{Scaling Analysis}
\label{sec:scaling}

We examine OFM's scaling behavior across model capacity and pre-training
problem diversity, measured by relative AOCC (Appendix~\ref{app:relative_aocc})
over the 10,000-FE budget.

\textbf{Model scaling.}
With the pre-training corpus fixed at 50,000 problems, mean relative AOCC
increases monotonically across nearly three orders of magnitude in parameter
count, rising from approximately 0.25 at 0.001B (1M) parameters to 0.28 at
0.01B (10M), 0.30 at 0.1B (100M), and 0.31 at 0.5B (500M), closely tracking a
power-law trend (Figure~\ref{fig:scaling}(a)). Unlike existing pre-trained
architectures whose performance degrades when enlarged under fixed compute
(Figure~1(a)), OFM consistently translates greater model capacity into
stronger search performance through generation-causal supervision and sparse
expert routing.

\textbf{Data scaling.}
Varying the number of pre-training problems at each model size shows
that broader problem exposure improves search across every capacity level
(Figure~\ref{fig:scaling}(b)). Increasing the training set from 5,000 to
50,000 problems raises mean relative AOCC at all four model sizes, lifting
the 0.5B model from approximately 0.28 to the highest score of 0.31.
Moreover, larger models exhibit higher sample efficiency with respect to
problem diversity, with the 0.1B and 0.5B models reaching strong performance
by 10,000 problems under a single source-pass epoch while smaller models
continue to benefit steadily across the full 50,000-problem corpus. Together,
these results confirm that jointly scaling model capacity and pre-training
problem diversity drives transferable black-box optimization performance.

%% file: tables/experiments_main.tex
\begin{table*}[!t]
\centering
\footnotesize
\caption{Average ranks (\(\downarrow\)) on synthetic benchmarks and applications.
\(+/-/=\) gives OFM's wins, losses, and ties against each baseline.
Bold marks the best rank and underlining marks the best baseline rank.}
\label{tab:main_comparison}
\begingroup
\footnotesize
\setlength{\tabcolsep}{2.25pt}
\renewcommand{\arraystretch}{1.07}
\arrayrulecolor{OFMRule}
\begin{adjustbox}{max width=\textwidth}
\begin{tabular}{@{}l*{10}{c}@{}}
\toprule
& \multicolumn{8}{c}{\textbf{Synthetic benchmarks}}
& \multicolumn{2}{c}{\textbf{Real-world applications}} \\
\cmidrule(lr){2-9}\cmidrule(l){10-11}
& \multicolumn{5}{c}{\textbf{BBOB}}
& \textbf{CEC2020} & \textbf{CEC2022} & \textbf{CEC2026}
& \textbf{UAV} & \shortstack{\textbf{Continuous}\\\textbf{control}} \\
\cmidrule(lr){2-6}\cmidrule(lr){7-7}\cmidrule(lr){8-8}\cmidrule(lr){9-9}\cmidrule(lr){10-10}\cmidrule(l){11-11}
\textbf{Method} & \(10\)D & \(30\)D & \(50\)D & \(70\)D & \(100\)D & \(20\)D & \(20\)D & \(30\)D & \(30\)D &  \\
\midrule
\rowcolor{OFMSectionGray}
\multicolumn{11}{@{}l}{\textit{Conventional optimizers}} \\
SHADE & 7.29~{\scriptsize (17/7/0)} & 5.08~{\scriptsize (19/5/0)} & 4.79~{\scriptsize (23/1/0)} & \underline{4.04}~{\scriptsize (21/3/0)} & \underline{3.83}~{\scriptsize (23/1/0)} & 6.30~{\scriptsize (8/2/0)} & 5.58~{\scriptsize (9/3/0)} & 7.17~{\scriptsize (29/0/0)} & 5.93~{\scriptsize (9/5/0)} & 9.67~{\scriptsize (9/0/0)} \\
JADE & \underline{5.42}~{\scriptsize (14/10/0)} & \underline{4.54}~{\scriptsize (19/5/0)} & \underline{4.04}~{\scriptsize (21/3/0)} & 4.29~{\scriptsize (22/2/0)} & 3.96~{\scriptsize (23/1/0)} & \underline{3.90}~{\scriptsize (6/4/0)} & \underline{4.58}~{\scriptsize (10/2/0)} & \underline{4.76}~{\scriptsize (26/3/0)} & 5.93~{\scriptsize (8/6/0)} & 8.56~{\scriptsize (9/0/0)} \\
SAHLPSO & 14.46~{\scriptsize (22/2/0)} & 14.04~{\scriptsize (23/1/0)} & 14.71~{\scriptsize (23/1/0)} & 14.92~{\scriptsize (23/1/0)} & 14.71~{\scriptsize (23/1/0)} & 14.00~{\scriptsize (10/0/0)} & 13.33~{\scriptsize (12/0/0)} & 13.93~{\scriptsize (29/0/0)} & 13.00~{\scriptsize (12/2/0)} & 8.00~{\scriptsize (9/0/0)} \\
SaDE & 5.62~{\scriptsize (16/8/0)} & 5.33~{\scriptsize (19/5/0)} & 5.71~{\scriptsize (22/2/0)} & 5.75~{\scriptsize (22/2/0)} & 7.04~{\scriptsize (23/1/0)} & 6.40~{\scriptsize (8/2/0)} & 5.17~{\scriptsize (9/3/0)} & 5.52~{\scriptsize (24/5/0)} & 7.14~{\scriptsize (10/4/0)} & 9.78~{\scriptsize (9/0/0)} \\
jDE & 9.46~{\scriptsize (17/7/0)} & 10.58~{\scriptsize (22/2/0)} & 11.50~{\scriptsize (23/1/0)} & 12.29~{\scriptsize (23/1/0)} & 12.29~{\scriptsize (23/1/0)} & 8.20~{\scriptsize (8/2/0)} & 9.17~{\scriptsize (10/2/0)} & 10.41~{\scriptsize (29/0/0)} & 9.43~{\scriptsize (11/3/0)} & 12.67~{\scriptsize (9/0/0)} \\
\midrule
\rowcolor{OFMSectionGray}
\multicolumn{11}{@{}l}{\textit{MetaBBO methods}} \\
GLEET & 7.08~{\scriptsize (19/5/0)} & 6.62~{\scriptsize (19/5/0)} & 7.08~{\scriptsize (21/3/0)} & 7.46~{\scriptsize (21/3/0)} & 7.29~{\scriptsize (21/3/0)} & 7.50~{\scriptsize (8/2/0)} & 7.83~{\scriptsize (10/2/0)} & 6.28~{\scriptsize (28/1/0)} & 7.07~{\scriptsize (10/4/0)} & 3.67~{\scriptsize (8/1/0)} \\
RLDE-AFL & 8.62~{\scriptsize (18/6/0)} & 8.04~{\scriptsize (20/4/0)} & 9.58~{\scriptsize (23/1/0)} & 10.29~{\scriptsize (23/1/0)} & 10.96~{\scriptsize (22/2/0)} & 7.10~{\scriptsize (7/3/0)} & 7.67~{\scriptsize (11/1/0)} & 6.17~{\scriptsize (25/4/0)} & 7.21~{\scriptsize (9/5/0)} & 6.89~{\scriptsize (9/0/0)} \\
DesignX & 6.46~{\scriptsize (14/10/0)} & 11.17~{\scriptsize (22/2/0)} & 9.46~{\scriptsize (22/2/0)} & 10.12~{\scriptsize (22/2/0)} & 11.46~{\scriptsize (24/0/0)} & 8.90~{\scriptsize (8/2/0)} & 7.42~{\scriptsize (9/3/0)} & 9.72~{\scriptsize (27/2/0)} & 7.14~{\scriptsize (10/4/0)} & 9.56~{\scriptsize (9/0/0)} \\
LGA & 16.21~{\scriptsize (23/1/0)} & 16.25~{\scriptsize (23/1/0)} & 16.50~{\scriptsize (23/1/0)} & 16.38~{\scriptsize (23/1/0)} & 16.29~{\scriptsize (22/2/0)} & 17.80~{\scriptsize (10/0/0)} & 17.42~{\scriptsize (12/0/0)} & 17.79~{\scriptsize (29/0/0)} & 13.64~{\scriptsize (12/2/0)} & 16.33~{\scriptsize (9/0/0)} \\
LDE & 10.29~{\scriptsize (19/5/0)} & 8.54~{\scriptsize (23/1/0)} & 8.21~{\scriptsize (23/1/0)} & 8.12~{\scriptsize (23/1/0)} & 7.79~{\scriptsize (24/0/0)} & 9.10~{\scriptsize (10/0/0)} & 8.92~{\scriptsize (10/2/0)} & 9.59~{\scriptsize (29/0/0)} & 8.00~{\scriptsize (11/3/0)} & 13.67~{\scriptsize (9/0/0)} \\
RLEPSO & 6.58~{\scriptsize (16/8/0)} & 6.62~{\scriptsize (20/4/0)} & 6.62~{\scriptsize (22/2/0)} & 6.54~{\scriptsize (22/2/0)} & 6.42~{\scriptsize (22/2/0)} & 7.10~{\scriptsize (10/0/0)} & 7.42~{\scriptsize (11/1/0)} & 5.41~{\scriptsize (26/3/0)} & 7.29~{\scriptsize (10/4/0)} & \underline{3.11}~{\scriptsize (8/1/0)} \\
RLDAS & 5.50~{\scriptsize (13/11/0)} & 11.46~{\scriptsize (22/2/0)} & 11.67~{\scriptsize (23/1/0)} & 12.08~{\scriptsize (23/1/0)} & 11.62~{\scriptsize (23/1/0)} & 10.90~{\scriptsize (8/2/0)} & 12.58~{\scriptsize (11/1/0)} & 12.79~{\scriptsize (29/0/0)} & 14.86~{\scriptsize (14/0/0)} & 14.67~{\scriptsize (9/0/0)} \\
ABOM & 10.50~{\scriptsize (19/5/0)} & 9.44~{\scriptsize (22/2/0)} & 10.00~{\scriptsize (22/2/0)} & 10.54~{\scriptsize (23/1/0)} & 11.54~{\scriptsize (22/2/0)} & 4.70~{\scriptsize (8/2/0)} & \underline{4.58}~{\scriptsize (8/4/0)} & 5.14~{\scriptsize (24/5/0)} & 12.43~{\scriptsize (12/2/0)} & 12.78~{\scriptsize (9/0/0)} \\
\midrule
\rowcolor{OFMSectionGray}
\multicolumn{11}{@{}l}{\textit{Pre-trained optimization models}} \\
POM & 11.29~{\scriptsize (19/5/0)} & 11.00~{\scriptsize (21/3/0)} & 10.83~{\scriptsize (22/2/0)} & 10.42~{\scriptsize (21/3/0)} & 9.17~{\scriptsize (20/4/0)} & 10.40~{\scriptsize (10/0/0)} & 9.83~{\scriptsize (11/1/0)} & 9.24~{\scriptsize (29/0/0)} & \underline{5.07}~{\scriptsize (9/5/0)} & 3.44~{\scriptsize (6/3/0)} \\
B2Opt & 13.96~{\scriptsize (21/3/0)} & 14.33~{\scriptsize (24/0/0)} & 14.04~{\scriptsize (24/0/0)} & 12.92~{\scriptsize (24/0/0)} & 11.88~{\scriptsize (23/1/0)} & 15.30~{\scriptsize (10/0/0)} & 15.25~{\scriptsize (12/0/0)} & 15.21~{\scriptsize (29/0/0)} & 14.64~{\scriptsize (13/1/0)} & 15.33~{\scriptsize (9/0/0)} \\
EvoTF & 11.00~{\scriptsize (22/2/0)} & 9.44~{\scriptsize (22/2/0)} & 9.00~{\scriptsize (23/1/0)} & 7.88~{\scriptsize (23/1/0)} & 7.83~{\scriptsize (23/1/0)} & 13.70~{\scriptsize (10/0/0)} & 15.25~{\scriptsize (12/0/0)} & 13.97~{\scriptsize (29/0/0)} & 15.57~{\scriptsize (12/2/0)} & 14.33~{\scriptsize (9/0/0)} \\
MetaDistill & 16.21~{\scriptsize (22/2/0)} & 15.54~{\scriptsize (21/3/0)} & 15.17~{\scriptsize (22/2/0)} & 14.79~{\scriptsize (21/3/0)} & 14.88~{\scriptsize (22/2/0)} & 16.60~{\scriptsize (10/0/0)} & 15.92~{\scriptsize (12/0/0)} & 16.10~{\scriptsize (29/0/0)} & 11.57~{\scriptsize (9/5/0)} & 6.67~{\scriptsize (6/3/0)} \\
\midrule
\rowcolor{OFMOursBody}
OFM & \textbf{5.04} & \textbf{2.96} & \textbf{2.08} & \textbf{2.17} & \textbf{2.04} & \textbf{3.10} & \textbf{3.08} & \textbf{1.79} & \textbf{5.07} & \textbf{1.89} \\
\bottomrule
\end{tabular}
\end{adjustbox}
\endgroup
\end{table*}

%% file: tables/experiments_highdim_main.tex
\begin{table}[!t]
\centering
\caption{High-dimensional results. \(+/-/=\) gives OFM's wins, losses, and ties against each baseline.
Bold marks the best rank and underlining marks the best baseline rank.}
\label{tab:highdim_comparison}
\begingroup
\footnotesize
\setlength{\tabcolsep}{2.8pt}
\renewcommand{\arraystretch}{1.13}
\arrayrulecolor{OFMRule}
\begin{adjustbox}{max width=\linewidth}
\begin{tabular}{@{}lcccc@{}}
\toprule
& \multicolumn{3}{c}{\textbf{BBOB}} & \textbf{CEC2013-LSGO} \\
\cmidrule(lr){2-4}\cmidrule(l){5-5}
\textbf{Method} & 500D & 1,000D & 5,000D & 905D / 1,000D \\
\midrule
\rowcolor{OFMSectionGray}
\multicolumn{5}{@{}l}{\textit{Conventional optimizers}} \\
SAHLPSO & 13.83~{\scriptsize (23/1/0)} & 13.92~{\scriptsize (24/0/0)} & 13.42~{\scriptsize (23/1/0)} & 12.33~{\scriptsize (14/1/0)} \\
MRPSO & \underline{5.04}~{\scriptsize (24/0/0)} & \underline{4.54}~{\scriptsize (24/0/0)} & 5.54~{\scriptsize (23/1/0)} & 5.20~{\scriptsize (12/3/0)} \\
MDG & 11.67~{\scriptsize (24/0/0)} & 10.04~{\scriptsize (24/0/0)} & 8.04~{\scriptsize (24/0/0)} & 11.20~{\scriptsize (15/0/0)} \\
RMPSO & 5.96~{\scriptsize (24/0/0)} & 7.62~{\scriptsize (24/0/0)} & 10.50~{\scriptsize (24/0/0)} & 7.13~{\scriptsize (11/4/0)} \\
CBCCO & 16.71~{\scriptsize (23/1/0)} & 16.67~{\scriptsize (24/0/0)} & 16.92~{\scriptsize (24/0/0)} & 16.40~{\scriptsize (15/0/0)} \\
LSMDE & 6.79~{\scriptsize (20/4/0)} & 6.08~{\scriptsize (21/3/0)} & \underline{5.17}~{\scriptsize (19/5/0)} & 8.60~{\scriptsize (14/1/0)} \\
SL-PSO-GS & 5.92~{\scriptsize (21/3/0)} & 6.29~{\scriptsize (22/2/0)} & 9.92~{\scriptsize (23/1/0)} & \underline{4.47}~{\scriptsize (10/5/0)} \\
sDMS-PSO & 10.58~{\scriptsize (23/1/0)} & 10.50~{\scriptsize (23/1/0)} & 5.38~{\scriptsize (19/5/0)} & 10.53~{\scriptsize (13/2/0)} \\
\midrule
\rowcolor{OFMSectionGray}
\multicolumn{5}{@{}l}{\textit{MetaBBO methods}} \\
GLEET & 8.62~{\scriptsize (23/1/0)} & 8.08~{\scriptsize (23/1/0)} & 8.67~{\scriptsize (23/1/0)} & 6.33~{\scriptsize (11/4/0)} \\
DesignX & 8.54~{\scriptsize (23/1/0)} & 8.71~{\scriptsize (23/1/0)} & 8.33~{\scriptsize (23/1/0)} & 9.07~{\scriptsize (14/1/0)} \\
LGA & 14.83~{\scriptsize (23/1/0)} & 14.96~{\scriptsize (23/1/0)} & 14.83~{\scriptsize (23/1/0)} & 13.60~{\scriptsize (13/2/0)} \\
LDE & 5.08~{\scriptsize (23/1/0)} & 5.00~{\scriptsize (24/0/0)} & 5.38~{\scriptsize (23/1/0)} & 4.67~{\scriptsize (10/5/0)} \\
RLEPSO & 5.38~{\scriptsize (23/1/0)} & 5.21~{\scriptsize (22/2/0)} & 5.29~{\scriptsize (21/3/0)} & 4.87~{\scriptsize (11/4/0)} \\
\midrule
\rowcolor{OFMSectionGray}
\multicolumn{5}{@{}l}{\textit{Pre-trained optimization models}} \\
POM & 8.12~{\scriptsize (22/2/0)} & 7.92~{\scriptsize (21/3/0)} & 7.58~{\scriptsize (22/2/0)} & 10.20~{\scriptsize (14/1/0)} \\
EvoTF & 12.04~{\scriptsize (24/0/0)} & 13.50~{\scriptsize (24/0/0)} & 14.96~{\scriptsize (24/0/0)} & 10.93~{\scriptsize (13/2/0)} \\
MetaDistill & 12.08~{\scriptsize (22/2/0)} & 12.33~{\scriptsize (23/1/0)} & 11.08~{\scriptsize (22/2/0)} & 14.13~{\scriptsize (15/0/0)} \\
\midrule
\rowcolor{OFMOursBody}
OFM & \textbf{1.79} & \textbf{1.62} & \textbf{2.00} & \textbf{3.33} \\
\bottomrule
\end{tabular}
\end{adjustbox}
\endgroup
\end{table}

%% file: tables/experiments_posttraining.tex
\begin{table}[!t]
    \centering
    \caption{Post-training ablation. $\mathord{+}/\mathord{-}/\mathord{=}$
    denotes wins, losses, and ties for OFM w/ RL against OFM w/o RL.}
    \label{tab:posttraining}
    \begingroup
    \footnotesize
    \setlength{\tabcolsep}{3.5pt}
    \renewcommand{\arraystretch}{0.95}
    \arrayrulecolor{OFMRule}
    \begin{tabular*}{\columnwidth}{@{\extracolsep{\fill}}lrr@{\hspace{10pt}}lrr@{}}
        \toprule
        \textbf{Benchmark} & \textbf{Dim.} & $\mathord{+}/\mathord{-}/\mathord{=}$ &
        \textbf{Benchmark} & \textbf{Dim.} & $\mathord{+}/\mathord{-}/\mathord{=}$ \\
        \midrule
        BBOB &  10 & 18/6/0 & CEC2020     &      20 &  9/1/0 \\
        BBOB &  30 & 18/6/0 & CEC2022     &      20 &  8/4/0 \\
        BBOB &  50 & 18/6/0 & CEC2026     &      30 & 23/6/0 \\
        BBOB &  70 & 18/6/0 & UAV         &      30 &  7/7/0 \\
        BBOB & 100 & 19/5/0 & Cont.\ ctrl & -- &  7/2/0 \\
        \bottomrule
    \end{tabular*}
    \endgroup
\end{table}

%% file: sections/related_work.tex
\section{Related Work}
\label{sec:related-work}

\subsection{Conventional Optimizers}
\label{sec:conventional-optimizers}

Conventional black-box optimizers adapt their search behavior online using
objective feedback collected within a single run \citep{audet2022nomad}.
In differential evolution, jDE attaches self-adapting mutation and crossover
parameters to individual solutions \citep{brest2006jde}, SaDE adjusts selection
probabilities across competing mutation strategies \citep{qin2009sade}, and
JADE and SHADE update parameter sampling distributions from archives and
memories of successful trials \citep{zhang2009jade,tanabe2013shade}.
Analogous within-run adaptation appears in particle swarm optimization through
role assignment, social demonstrator selection, and dynamic subswarm
regrouping \citep{cheng2014demonstrator,liang2015sdmspso,tao2021sahlpso}.

To scale heuristic search to high-dimensional spaces, large-scale optimizers
further introduce structural decomposition or dimensionality reduction.
Cooperative coevolution partitions variables into lower-dimensional
subproblems via random grouping \citep{yang2008coevolution} or interaction-probing
differential grouping \citep{ma2022mdg,jia2022cbcco}, while alternative
approaches construct low-dimensional population subspaces
\citep{fonseca2023lsmde} or matrix-based particle updates
\citep{jiang2026mrpso,duan2026rmpso}. Despite their effectiveness, these
optimizers rely on handcrafted update and adaptation rules and restart from
scratch on each new problem instance, motivating learning-based approaches
that transfer search experience across problems.

\subsection{Meta-Black-Box Optimization}
\label{sec:meta-black-box-optimization}

Meta-black-box optimization (MetaBBO) leverages optimization experience to
automate the control or construction of search procedures. A major line of
work trains reinforcement learning policies to steer handcrafted base
optimizers during a run: LDE \citep{sun2021lde} and GLEET \citep{ma2024gleet}
dynamically regulate continuous control parameters, RLEPSO
\citep{yin2022rlepso} and RLDE-AFL \citep{guo2025rldeafl} adapt operator
ensembles and differential evolution configurations, RLDAS
\citep{guo2024rldas} switches among candidate algorithms, and DesignX
\citep{designx2025} assembles custom optimizers from modular search
components. Rather than controlling predefined heuristics, LES
\citep{lange2023les} and LGA \citep{lange2023lga} parameterize update rules
with compact neural modules and optimize their meta-parameters through an
outer evolutionary search over training tasks.

Meta-learning can also operate online without offline meta-training: ABOM
\citep{wang2026abom} fits neural operator parameters directly on populations
evaluated during the target search, trading cross-problem prior knowledge for
test-time parameter updates. While effective within their target settings,
controller-based MetaBBO methods remain bounded by the expressiveness of
predefined search operators, whereas online RL and outer-loop meta-search
require sequential rollouts with repeated objective evaluations during
training, constraining both model capacity and training problem diversity.
Pre-trained optimization models instead learn direct candidate-generation
policies offline and adapt purely in context at deployment.

\subsection{Pre-trained Optimization Models}
\label{sec:pretrained-optimizers}

One family of pre-trained optimizers targets sequential, small-budget
black-box optimization, a regime traditionally addressed by Bayesian
optimization. OptFormer \citep{chen2022optformer} models historical
hyperparameter tuning logs to jointly predict objective values and sequential
query proposals, RIBBO \citep{song2025ribbo} learns regret-conditioned query
policies from trajectories collected across multiple optimizers, and
ZeroShotOpt \citep{meindl2025zeroshotopt} pre-trains acquisition policies on
Bayesian optimization rollouts over synthetic Gaussian process priors. Because these formulations serialize individual evaluations or even individual
coordinates into token sequences, their context length grows rapidly, limiting
scalability to thousands of evaluations in higher-dimensional spaces.

For population-based search, recent methods pre-train neural update operators
over candidate populations. POM \citep{li2024pom}, B2Opt
\citep{li2025b2opt}, and OKAEM \citep{wang2026okaem} generate candidate
updates conditioned primarily on the current population state without tracking
multi-generation individual histories, with OKAEM relying on test-time
parameter adaptation on the target task. EvoTF \citep{lange2024evotf} applies
a causal Transformer to population summary histories to update a single shared
Gaussian search distribution, whereas A2M \citep{yao2026am} models specific
evolutionary algorithms as neural operators over population and individual
histories. From a training perspective, MetaDistill \citep{han2026metadistill}
distills heterogeneous teachers by matching population statistics. Despite
these advances, existing population-based models are typically trained on
narrow sets of base functions with compact dense architectures, constrained by
online rollout-coupled training or coordinate-level attention costs.

OFM advances this line of work toward a scalable foundation model. By
encoding each complete solution as a continuous token and combining
within-generation population attention, causal temporal attention along
individual trajectories, and sparse mixture-of-experts layers, OFM expands
model capacity to 0.5B parameters while supervising entire trajectory suffixes
of accepted teacher displacements in a single forward pass. Coupled with
coverage-aware pre-training across 50,000 compositional landscapes and
reinforcement learning on its own rollouts, OFM acquires
reusable in-context search strategies that transfer zero-shot across diverse
benchmarks and real-world applications.

%% file: sections/conclusion.tex
\section{Conclusion}
\label{sec:conclusion}

We presented the Optimization Foundation Model (OFM), a 0.5B-parameter
black-box optimizer built on a generation-causal architecture that jointly
models population interactions and individual search histories, enabling
parallel supervision across search steps alongside sparse expert computation.
Pre-trained on 5M trajectories from 50K synthetic problems and refined through
reinforcement learning using objective feedback, OFM achieves the best average
rank across synthetic benchmark suites and real-world applications, while
extending effectively to high-dimensional benchmarks through coordinate
grouping. Together with consistent gains across model and data scaling
experiments, our findings support learning black-box optimization as a broadly
transferable capability.

Viewing OFM as a reusable optimization backbone opens two primary avenues for
future work. First, whereas all experiments in this work evaluated OFM with
fixed parameters, the pre-trained policy provides a strong initialization for
downstream fine-tuning: adapting OFM via parameter-efficient updates or
domain-targeted reinforcement learning can specialize its search strategy to
recurring problem families in engineering design, scientific discovery, and
control. Second, extending OFM beyond deterministic, bound-constrained,
single-objective continuous domains will substantially broaden its practical
scope, including handling explicit constraints, multi-objective trade-offs,
noisy or expensive evaluations coupled with surrogate modeling, and mixed
discrete--continuous decision spaces.

%% file: sections/model_training_details.tex
\section{Model and Training Details}
\label{app:model_training}

This appendix specifies the state features, decoder computations, and training
objectives underlying Section~\ref{sec:building}. Appendix~\ref{app:experience_construction}
describes the construction of the trajectory corpus.

\subsection{Architecture and Search Execution}
\label{app:architecture_details}

We first specify how population states become tokens, then describe how the
decoder transforms these tokens into continuous actions. The feature and
attention definitions also determine when encoded history can be reused.

\subsubsection{Population-Aware Tokenization}
\label{app:tokenization_details}

To express solutions from different problems in a common coordinate range,
we normalize each solution as
$\bar{\mathbf x}_{t,i}=2(\mathbf x_{t,i}-\mathbf l)
\oslash(\mathbf u-\mathbf l)-\mathbf 1$, where $\oslash$ denotes element-wise
division. The population center and coordinate-wise scale are
\begin{equation}
\begin{aligned}
\mathbf c_t
  &=\frac{1}{N}\sum_{i=1}^{N}\bar{\mathbf x}_{t,i},\\
s_{t,j}
  &=\max\left\{
      \sqrt{\frac{1}{N}\sum_{i=1}^{N}
      (\bar x_{t,i,j}-c_{t,j})^2},\epsilon_s\right\}.
\end{aligned}
\label{eq:population_scale}
\end{equation}
The scale floor keeps the following relative coordinates defined even when
individuals coincide:
\begin{equation}
\begin{aligned}
\mathbf q_{t,i}
  &=\operatorname{clip}\!\left(
      (\bar{\mathbf x}_{t,i}-\mathbf c_t)\oslash\mathbf s_t,
      -c_x,c_x\right),\\
\mathbf g_t&=[\mathbf c_t;\beta_g^{-1}\log\mathbf s_t].
\end{aligned}
\label{eq:geometry}
\end{equation}
Normalized coordinates retain location within the domain. Relative coordinates
describe an individual's position in units of population dispersion, while
$\mathbf g_t$ supplies the center and scale of that population. Clipping bounds
the relative-coordinate inputs without changing the stored solutions.

For $N\geq2$, objective feedback combines relative ordering with standardized
objective values:
\begin{equation}
\begin{aligned}
r_{t,i}
  &=\frac{1}{N-1}\sum_{k=1}^{N}\mathbb I[y_{t,k}<y_{t,i}],\\
\zeta_{t,i}
  &=\operatorname{clip}\!\left(
     \frac{y_{t,i}-\bar y_t}
          {\max\{\operatorname{Std}(\mathbf y_t),\epsilon_y\}},
     -c_y,c_y\right).
\end{aligned}
\label{eq:fitness}
\end{equation}
Here, $\bar y_t$ is the population mean and $\operatorname{Std}$ uses divisor
$N$. The denominator $N-1$ normalizes over other individuals, and ties do
not count as strictly better values.
For $D\leq D_{\max}$, coordinate feature blocks are padded and a mask
$\mathbf m$ identifies valid dimensions within each solution token.
This coordinate mask is embedded through $E_d(\mathbf m)$; padding tokens
in packed histories are excluded by separate sequence masks.
The five branches in
Equation~\ref{eq:ofm_token_embedding_main} each apply an independently
parameterized linear projection, GELU, and LayerNorm to produce a
$d$-dimensional embedding. Every feature uses its own population state and
the fixed bounds and mask; future evaluations do not renormalize earlier
inputs. Table~\ref{tab:architecture_settings} lists the feature constants.

\subsubsection{Generation-Causal Decoding}
\label{app:decoding_details}

The history is indexed by generation and individual. For a query at $(t,i)$,
population attention (PA) accesses all tokens $(t,k)$ in the same observed
generation, whereas temporal attention (TA) accesses $(\tau,i)$ for
$s\leq\tau\leq t$. The temporal mask excludes future states. Population
attention can be bidirectional because every individual in the current state
has already been evaluated.

The axial attention stages apply PA before TA \citep{ho2019axial}, followed
by a token-wise MoE. TA therefore receives representations that already
contain population context. Individual slots retain parent--child
correspondence across generations and are not reordered by objective value.
Rotary embeddings act only on temporal queries and keys, with positions
measured from the start of the supplied history \citep{su2021roformer}; the
population axis has no individual-index positional encoding.

PA and TA have independent parameters. Each of the three sublayers uses
pre-LayerNorm and a residual branch with dropout and a learnable channel-wise
LayerScale vector \citep{touvron2021going}. A final LayerNorm follows the
decoder stack.

\subsubsection{Scaling Capacity with Sparse Experts}
\label{app:moe_details}

The MoE increases the capacity of the token-wise transformation by selecting
among $E$ experts for each contextualized representation.
For a token representation $\mathbf v\in\mathbb R^d$ supplied to the MoE,
a learned matrix $W_r\in\mathbb R^{E\times d}$ produces the router logits
$\mathbf g(\mathbf v)=W_r\mathbf v$.
The set $\mathcal I(\mathbf v)$ contains the indices of the $K$ largest
logits, so each token activates $K$ of the $E$ experts.
The selected expert outputs are mixed as
\begin{equation}
\begin{aligned}
\alpha_e(\mathbf v)
  &=\frac{\exp(g_e(\mathbf v))}
          {\sum_{e'\in\mathcal I(\mathbf v)}\exp(g_{e'}(\mathbf v))},\\
\operatorname{MoE}(\mathbf v)
  &=\sum_{e\in\mathcal I(\mathbf v)}\alpha_e(\mathbf v)F_e(\mathbf v).
\end{aligned}
\label{eq:moe}
\end{equation}
Mixing weights are normalized over the selected experts. Each $F_e$ is a
two-layer GELU feed-forward network of intermediate width
$d_{\mathrm{ff}}$, with dropout between its linear layers. Routing is computed
separately for each token and layer, allowing different expert combinations
within the same population. Only the selected experts are evaluated for that
token. The training objectives below specify the routing regularizers.

\begin{table}[t]
\centering
\caption{Architecture and feature configuration.}
\label{tab:architecture_settings}
\small
\begin{tabular}{ll}
\toprule
Setting & Value \\
\midrule
Maximum input dimension $D_{\max}$ & $100$ \\
Geometric feature constants $(\epsilon_s,c_x,\beta_g)$ & $(0.002,32,14)$ \\
Objective feature constants $(\epsilon_y,c_y)$ & $(10^{-12},8)$ \\
Decoder depth $L$ and width $d$ & $12$, $768$ \\
Heads per attention module & $12$ \\
Experts per block $E$ and active experts $K$ & $16$, $4$ \\
Expert intermediate width $d_{\mathrm{ff}}$ & $1536$ \\
Total / active parameters per token & Approximately 0.5B / 0.17B \\
\bottomrule
\end{tabular}
\end{table}

\subsubsection{Continuous Displacement Decoding}
\label{app:displacement_details}

Two independent two-layer GELU heads map the final normalized representation
$\mathbf h^{\mathrm{out}}_{t,i}$ to a relative mean and bounded log variance:
\begin{equation}
\begin{aligned}
\boldsymbol\mu_{t,i}&=G_\mu(\mathbf h^{\mathrm{out}}_{t,i}),\\
\log(\boldsymbol\sigma_{t,i}^{2})
  &=\log(\sigma_{\min}^{2})
   +\log\!\left(\frac{\sigma_{\max}^{2}}{\sigma_{\min}^{2}}\right)
    \operatorname{sigmoid}\!\left(
      G_{\mathrm{var}}(\mathbf h^{\mathrm{out}}_{t,i})\right).
\end{aligned}
\label{eq:heads}
\end{equation}
Operations are element-wise. For valid coordinates $1\leq j\leq D$,
$\sigma_{t,i,j}$ is the standard deviation in population-relative
coordinates, with fixed bounds
$0<\sigma_{\min}\leq\sigma_{t,i,j}\leq\sigma_{\max}$.
The corresponding normalized-domain displacement has standard deviation
$s_{t,j}\sigma_{t,i,j}$. The mean is unconstrained, and padded coordinates
are excluded from the action.
Both training stages use $\log(\sigma_{\min}^2)=-18$ and
$\log(\sigma_{\max}^2)=4$.
Equation~\ref{eq:sample} samples the normalized-domain displacement using
the current population scale. Mapping it back gives
$\widehat{\boldsymbol\delta}_{t,i}
=\tfrac12(\mathbf u-\mathbf l)\odot\bar{\boldsymbol\delta}_{t,i}$.
An infeasible coordinate is replaced by the midpoint between its parent
coordinate and the violated boundary. Evaluation and greedy selection then
produce the next state according to Equation~\ref{eq:feedback}.

During search with fixed parameters, state-local features, stable individual
slots, and causal attention ensure that appending generations to the same
supplied history leaves earlier representations unchanged. Each layer can
therefore cache its temporal keys
and values: population attention encodes the new generation, while temporal
attention reuses the cached history. The selected population and its values
become the next input. A truncated or restarted history is re-encoded. Combined with top-4 sparse expert routing (activating approximately 0.17B of the 0.5B parameters per token), temporal KV caching keeps policy inference to a few milliseconds per generation on a single GPU, making neural overhead small relative to simulation- or experiment-based black-box evaluations.

\subsection{Pre-training Objective and Optimization}
\label{app:pretraining_details}

\subsubsection{Suffix Sampling and Accepted-Transition Supervision}
Each complete trajectory contains $G=99$ population transitions and
$100$ states. For a sampled starting generation $s$, the training contexts are
\begin{equation}
\mathcal{H}_t = (\mathcal{S}_s, \dots, \mathcal{S}_t), \qquad s \in \{0, \dots, G - 1\}, \quad s \le t < G.
\label{eq:suffix}
\end{equation}
Temporal positions restart at zero for each suffix.
The recorded states provide teacher-forced inputs for parallel prediction
at its $G-s$ transition positions. A pack combines one or more suffixes of
a common problem dimension into one training input, with attention masked
across suffix boundaries. Padded sequence positions contribute neither
displacement supervision nor routing statistics; padded coordinates are
excluded from the displacement loss. Sampling changes the visible history
without rerunning the teacher or evaluating the objective again.

Acceptance is recorded after boundary repair and includes ties under
greedy selection. For an accepted displacement, the coordinate target is
\begin{equation}
\xi_{t,i,j}=\frac{\bar\delta^{\mathrm{acc}}_{t,i,j}}{s_{t,j}},
\qquad 1\le j\le D,
\label{eq:target}
\end{equation}
using the parent population scale in Equation~\ref{eq:population_scale}.
Targets are not clipped. The explicit acceptance indicator distinguishes
rejection from an accepted zero displacement; all individuals remain in
the context regardless of acceptance.
Let $\mathcal B$ index the trajectory suffixes contained in the global
training batch, irrespective of how they are packed.
For suffix $b\in\mathcal B$, let $s_b$, $D_b$, and $a_{b,t,i}$ denote its
starting generation, true dimension, and acceptance indicator, respectively.
The supervised scalar coordinates are
\begin{equation}
\begin{aligned}
\mathcal A=\{(b,t,i,j):{}&b\in\mathcal B,\ s_b\le t<G,\\
&1\le i\le N,\ 1\le j\le D_b,\ a_{b,t,i}=1\}.
\end{aligned}
\label{eq:accepted_set}
\end{equation}
Writing $k=(b,t,i,j)\in\mathcal A$, $p_{\theta,k}$ in
Equation~\ref{eq:ofm_nll_main} is the density of the predicted scalar
Gaussian $\mathcal N(\mu_k,\sigma_k^2)$.
The reduction averages over accepted coordinates, with an empty set
contributing zero. It therefore fits accepted, repaired displacements
conditional on the supplied history. Individuals whose proposals are rejected
remain in the context without contributing displacement targets.

\subsubsection{Sparse-Routing Regularization and Optimization}
The auxiliary losses cover all non-padding population tokens, including
individuals whose proposals are rejected.
Let $\ell\in\{1,\ldots,L\}$ index decoder layers and let $M$ be the number
of non-padding individual tokens in the global training batch.
Each token represents one individual at one generation and selects
$K$ of the $E$ experts, giving $KM$ token--expert assignments.
For token $n$ at layer $\ell$, let $g_{n,e}^{(\ell)}$ be the router logit
for expert $e$ and let $\mathcal I_n^{(\ell)}$ be the selected expert set.
The mean routing probability and assignment fraction are
\begin{equation}
\begin{aligned}
\bar\rho_e^{(\ell)}
 &=\frac1M\sum_{n=1}^{M}
   \frac{\exp(g_{n,e}^{(\ell)})}
        {\sum_{e'=1}^{E}\exp(g_{n,e'}^{(\ell)})},\\
\gamma_e^{(\ell)}
 &=\frac1{KM}\sum_{n=1}^{M}\mathbb I[e\in\mathcal I_n^{(\ell)}].
\end{aligned}
\label{eq:routing_statistics}
\end{equation}
The probabilities in $\bar\rho_e^{(\ell)}$ are normalized over all $E$
experts, whereas the mixing weights $\alpha_e$ in Equation~\ref{eq:moe}
are normalized only over the selected experts.
Dividing assignment counts by $KM$ gives $\sum_e\gamma_e^{(\ell)}=1$.
The load-balancing and router $z$-loss terms
\citep{lepikhin2020gshard,zoph2022stmoe} are
\begin{equation}
\begin{aligned}
\mathcal L_{\mathrm{bal}}^{(\ell)}
 &=E\sum_{e=1}^{E}\gamma_e^{(\ell)}\bar\rho_e^{(\ell)},\\
\mathcal L_z^{(\ell)}
 &=\frac1M\sum_{n=1}^{M}
 \left[\log\sum_{e=1}^{E}\exp(g_{n,e}^{(\ell)})\right]^2.
\end{aligned}
\label{eq:router_losses}
\end{equation}
The former discourages concentrated routing; the latter regularizes the
router log-partition scale. Averaging over the $L$ decoder layers gives
the complete objective
\begin{equation}
\mathcal L_{\mathrm{PT}}
=\mathcal L_{\mathrm{NLL}}+\frac1L\sum_{\ell=1}^{L}
\left(\lambda_{\mathrm{bal}}\mathcal L_{\mathrm{bal}}^{(\ell)}
+\lambda_z\mathcal L_z^{(\ell)}\right).
\label{eq:pretraining}
\end{equation}
We train from scratch using AdamW \citep{loshchilov2019adamw} with the
settings in Table~\ref{tab:pretraining_settings}. One source-pass epoch
samples one random suffix from each of the five million source trajectories;
after packing, the final incomplete global batch is discarded. The resulting
E1 checkpoint uses $250{,}025{,}255$ effective population transitions over
$5{,}129$ optimizer updates. Effective transitions count non-padding
transition positions in retained batches, before acceptance masking.
Each position corresponds to one full population update.
The complete corpus contains $495$ million transitions before suffix sampling
(Appendix~\ref{app:experience_construction}). E1 serves as the pre-trained
baseline and RL initialization.

\begin{table}[htbp]
\centering
\small
\caption{Pre-training optimization settings.}
\label{tab:pretraining_settings}
\begin{tabular}{@{}>{\raggedright\arraybackslash}p{0.40\linewidth}>{\raggedright\arraybackslash}p{0.56\linewidth}@{}}
\toprule
Setting & Value \\
\midrule
Optimizer & AdamW \\
Hardware & $16$ NVIDIA A800 GPUs ($80$\,GB each) \\
Checkpoint used & One source-pass epoch ($250{,}025{,}255$ effective population transitions; $5{,}129$ optimizer updates) \\
Peak learning rate & $2\times10^{-4}$ \\
Linear warmup & $24.75$M effective population transitions \\
Schedule after warmup & Cosine decay to $10^{-5}$ \\
Global batch size & $512$ packs ($32$ packs per GPU) \\
Log-variance range & $[-18,4]$ \\
Weight decay / global gradient-norm limit & $10^{-4}$ / $1.0$ \\
Load-balancing / router $z$-loss coefficients & $0.003$ / $0.001$ \\
\bottomrule
\end{tabular}
\end{table}

\subsection{RL Post-training Details}
\label{app:rl_details}

\subsubsection{Tasks and Initialization}
\label{app:rl_protocol}
RL initializes the policy and a separate frozen reference from the same
pre-training E1 checkpoint. The task pool combines $5{,}000$ functions
selected from the pre-training library with the ten dimensions
$D\in\{10,20,\ldots,100\}$, yielding $50{,}000$ function--dimension tasks.
Each global task batch contains $640$ tasks, with $64$ per dimension,
and each task begins with a Latin-hypercube population.
Within a segment, each task generates $J$ rollouts of $H$ population
updates from its current shared history. The rollouts from all tasks
form a fresh rollout batch for one optimizer update.
We use $q$ to index tasks, $b$ to index rollouts, and
$t\in\{1,\ldots,H\}$ to index decisions within a segment.
The segment index is omitted throughout this subsection.
Table~\ref{tab:rl_settings} gives the task and optimization settings.

\begin{table}[htbp]
\centering
\small
\caption{RL post-training settings. Context lengths count population states.}
\label{tab:rl_settings}
\begin{tabular}{@{}>{\raggedright\arraybackslash}p{0.40\linewidth}>{\raggedright\arraybackslash}p{0.56\linewidth}@{}}
\toprule
Setting & Value \\
\midrule
Initial checkpoint & OFM $0.5$B pre-training E1 \\
Hardware & $16$ NVIDIA A800 GPUs ($80$\,GB each) \\
Task pool & $5{,}000$ pre-training functions $\times$ $10$ dimensions \\
Dimensions & $10,20,\ldots,100$ \\
Population size $N$ & $100$ \\
Rollouts per segment $J$ / generations per rollout $H$ & $8$ / $10$ \\
Segments per task initialization & $10$ \\
Global task batch size & $640$ ($40$ per GPU; $64$ per dimension) \\
Training length & One task-pool epoch with drop-last: $78$ task batches, $780$ optimizer updates \\
Retained history / maximum decision context & $5$ / $14$ states \\
Optimizer / learning rate / weight decay & AdamW / constant $3\times10^{-6}$ / $0$ \\
Global gradient-norm limit & $1.0$ \\
KL / load-balancing / router $z$-loss coefficients & $0.01$ / $0.003$ / $0.001$ \\
Log-variance range & $[-18,4]$ \\
Dropout during collection and updates & Disabled \\
\bottomrule
\end{tabular}
\end{table}

\subsubsection{Reward Normalization}
Let $\mathbf y_{q,0}$ contain the objective values at task initialization,
before the first segment, and let $Q_p$ denote the empirical $p$-quantile.
For the current segment, $u_q$ is the best objective value in the shared
starting population. The scale in
Equation~\ref{eq:ofm_branch_reward} is
\begin{equation}
\begin{aligned}
s_q^{\mathrm{reward}}
 &=\max\left\{Q_{0.75}(\mathbf y_{q,0})-Q_{0.25}(\mathbf y_{q,0}),
 \left|Q_{0.50}(\mathbf y_{q,0})-\min_i y_{q,0,i}\right|,10^{-12}\right\},\\
c_q&=\max\left\{|u_q|,\sqrt{\epsilon_{64}}\,s_q^{\mathrm{reward}}\right\},
\end{aligned}
\label{eq:rl_scale}
\end{equation}
where $\epsilon_{64}$ is double-precision machine epsilon.
The scale $s_q^{\mathrm{reward}}$ is computed once at task initialization
and held fixed across its ten segments. The values $u_q$ and $c_q$ are
recomputed at each segment boundary and shared by its $J$ rollouts.
Greedy selection ensures that the terminal best value $v_{qb}$ satisfies
$v_{qb}\le u_q$.
Within each task and segment, let $\bar R_q$ and $d_q$ denote the mean
and standard deviation (divisor $J$) of all $J$ rollout rewards, and let
$m_q=\max_b|R_{qb}|$. We set
\begin{equation}
\widehat A_{qb}=
\begin{cases}
(R_{qb}-\bar R_q)/d_q,&d_q>10^{-12}m_q,\\
0,&\text{otherwise}.
\end{cases}
\label{eq:rl_advantage}
\end{equation}
This assigns zero advantage when reward variation is numerically
negligible; the KL and routing regularizers remain in the loss.
All decisions within a rollout receive the same advantage.

\subsubsection{Population-Action Likelihood and Policy Update}
\label{app:rl_objective}
For task dimension $D_q$, the relative action
$\mathbf V_{qbt}\in\mathbb R^{N\times D_q}$ contains one entry per individual
and valid coordinate, before population-scale multiplication or boundary repair.
The Gaussian heads evaluated on $\mathcal H_{qbt}$ define
$\widetilde\pi_\theta$ in these relative coordinates. The population-scale
and domain-coordinate transformations in Appendix~\ref{app:displacement_details}
induce the displacement policy $\pi_\theta$ in Equation~\ref{eq:policy}.
The joint log density is
\begin{equation}
\log\widetilde\pi_\theta(\mathbf V_{qbt}\mid\mathcal H_{qbt})
=-\frac12\sum_{i=1}^{N}\sum_{j=1}^{D_q}
\left[\log(2\pi\sigma_{\theta,qbtij}^2)
+\frac{(V_{qbtij}-\mu_{\theta,qbtij})^2}{\sigma_{\theta,qbtij}^2}\right].
\label{eq:rl_log_density}
\end{equation}
Every sampled proposal contributes, including those later rejected.
Actions, observed histories, and advantages are held fixed during
differentiation. Thus RL scores the sampled actions, whereas pre-training
fits accepted displacements after repair.

Each freshly collected rollout batch is used for a single on-policy optimizer
update before refreshing the collection parameters, while the reference policy
$\widetilde\pi_{\mathrm{ref}}$ remains fixed at the pre-trained checkpoint
throughout post-training. Angle brackets denote the mean over tasks, rollouts,
and decisions in the current segment batch, and each update directly
differentiates the local objective in Equation~\ref{eq:ofm_rl_local}.

The frozen reference regularizes this update through the analytic KL
between the two joint Gaussian policies on the same history:
\begin{equation}
\begin{aligned}
\mathcal K_{qbt}
 &=D_{\mathrm{KL}}\!\left(
 \widetilde\pi_\theta(\cdot\mid\mathcal H_{qbt})\,
 \Vert\,\widetilde\pi_{\mathrm{ref}}(\cdot\mid\mathcal H_{qbt})\right)\\
 &=\frac12\sum_{i=1}^{N}\sum_{j=1}^{D_q}
 \left[\log\frac{\sigma_{\mathrm{ref}}^2}{\sigma_\theta^2}
 +\frac{\sigma_\theta^2+(\mu_\theta-\mu_{\mathrm{ref}})^2}
 {\sigma_{\mathrm{ref}}^2}-1\right]_{qbtij}.
\end{aligned}
\label{eq:rl_analytic_kl}
\end{equation}
Both the log density and KL sum over the $N D_q$ valid scalar action
coordinates before the outer average over tasks, rollouts, and decisions.
For routing regularization, the loss forms in Equation~\ref{eq:router_losses}
are computed over groups of four rollouts from the same task at the same
decision. Each group supplies $M=4N$ current-generation tokens.
These groups are used for routing statistics; reward standardization uses
all $J=8$ rollouts of the task.
Averaging the auxiliary losses over groups, tasks, decisions, and layers
gives $\mathcal L_{\mathrm{bal}}^{\mathrm{RL}}$ and
$\mathcal L_z^{\mathrm{RL}}$. The routing term is
$\mathcal L_{\mathrm{route}}^{\mathrm{RL}}
=\lambda_{\mathrm{bal}}\mathcal L_{\mathrm{bal}}^{\mathrm{RL}}
+\lambda_z\mathcal L_z^{\mathrm{RL}}$,
with coefficients listed in Table~\ref{tab:rl_settings}.

\subsubsection{Rollout Continuation}
\label{app:rl_optimization}
After a segment, one rollout is selected uniformly, independently of
reward, and up to five of its most recent population states supply the
next shared history, exposing subsequent updates to diverse intermediate
search states including recovery from suboptimal trajectories. Each population
update appends one evaluated, selected state. With five retained states and
$H=10$ decisions, the longest decision context contains $5+(H-1)=14$ states;
the state produced by the final decision is appended after that decision.
A new task batch is initialized after ten segments.

Training makes one pass over the task pool, discarding the final incomplete
global task batch. The $78$ complete task batches retain $49{,}920$ tasks
and omit the remaining $80$. Each task batch undergoes ten segments,
with one fresh rollout batch and one optimizer update per segment, giving
$780$ optimizer updates in total. Within each segment, each task produces
$J=8$ rollouts, each spanning $H=10$ population generations.

%% file: sections/experience_construction.tex
\clearpage
\section{Corpus Construction Details}
\label{app:experience_construction}

This appendix details the three stages of corpus construction in
Section~\ref{sec:data}.

\subsection{Compositional Problem Generation}
\label{app:problem_generation}

Each objective is a noiseless function on \([-5,5]^D\). We build its
expression tree from the components in Table~\ref{tab:problem_components},
with a maximum depth of three and at most twelve leaves. The leaves evaluate
base functions, analytic formulas, or atomic operations, and its internal nodes combine the
outputs of their children. Before combining the children, we rescale each
child's output using its values at fixed calibration points so that a large
raw magnitude does not dominate the composition. For example, a grouped
composition node \(v\) transforms its input \(\mathbf{x}\) and combines the
\(K\) calibrated child functions \(F_k\) as
\begin{equation}
\mathbf{z}=T_v(\mathbf{x}), \qquad
g_v(\mathbf{x})=\sum_{k=1}^{K}w_k F_k(\mathbf{z}_{I_k}), \qquad
w_k>0,\quad \sum_{k=1}^{K}w_k=1 .
\label{eq:problem_group}
\end{equation}
Here \(T_v\) is the node's coordinate transformation, \(I_k\) indexes the
coordinates passed to child \(k\), and \(w_k\) weights its contribution to
the node output \(g_v\). If two groups overlap, varying a shared coordinate
can change both child outputs. For each dimension and instance, we fix the
groups and transformations before search begins, so the teacher queries the
same deterministic objective throughout a run.

\begin{table}[H]
\centering
\small
\caption{Components and composition rules of the synthetic
problem grammar.}
\label{tab:problem_components}
\renewcommand{\arraystretch}{1.15}
\begin{tabular}{@{}>{\raggedright\arraybackslash}p{0.19\textwidth}>{\raggedright\arraybackslash}p{0.77\textwidth}@{}}
\toprule
Component & Available constructions \\
\midrule
Named functions & Sphere, Ellipsoid, Bent Cigar, Discus, Different Powers, Rosenbrock, Rastrigin, Ackley, Griewank, Schwefel, Levy, Weierstrass, Schaffer F7, Katsuura, Zakharov, Sharp Ridge, Step Ellipsoid, Expanded Schaffer, $L_1$, $L_\infty$, $L_p$, Salomon, Alpine, Quartic, Cosine Mixture, Radial Ripple, Log Bowl, Saturated Bowl, Double Funnel, Schwefel 1.2, Griewank--Rosenbrock, HappyCat, HGBat, Attractive Sector, Double Well, Gaussian Basin, Linear Slope, Lunacek, Modified Schwefel, and Gallagher. \\
Analytic formulas & Coordinate profiles include power, saturating, logarithmic, quantized, and periodic responses. Interaction rules include coordinate means, neighbor differences/products, cumulative coupling, radial terms, and maximum-based aggregation. Modulations include identity, oscillation, quantization, asymmetric penalties, and secondary basins. Each axis has ten choices. \\
Atomic operations & Projection, projection power, periodic projection, adjacent difference, cumulative energy, index-weighted energy, entropy-based energy, and quantization. \\
Additive and grouped composition & Weighted sum; hybrid composition over disjoint coordinate groups; overlapping groups with chain, ring, or hub layouts. \\
Spatial and output composition & Distance-weighted composition; minimum/maximum envelope; logarithmic mixture; gated combination; piecewise construction. \\
Interaction and symbolic composition & Graph-based interaction; spectral construction; symbolic composition using controlled unary and binary operations. \\
Coordinate transformations & Random shifts, conditioning, identity/block/butterfly rotations, and nonlinear warps selected from power, oscillatory, asymmetric, wave, signed-log, and hyperbolic-tangent transformations. \\
\bottomrule
\end{tabular}
\end{table}

Different expressions can produce similar landscapes. To identify them, we
evaluate each objective at matched probe locations in seven dimensions
(\(10,20,50,100,500,1000,5000\)). At each dimension, eleven descriptors
summarize objective values, responses to local perturbations, interactions
between coordinates, and progress in short search runs. We discard invalid
or nearly constant objectives and use the resulting 77-feature profiles to
screen out near-duplicate landscapes. Probing up to 500, 1000, and 5000 dimensions verifies that composed expressions remain numerically well-conditioned and non-degenerate as dimensionality scales, while all pre-training trajectories are collected solely at dimensions from 10 to 100.

\subsection{Problem-Specific Teacher Search}
\label{app:teacher_search}

For each problem, we select a teacher configuration that specifies the
coefficients, exploration parameters, and history window of a shared update
rule. For individual \(i\) at normalized position \(\bar{\mathbf{x}}_{t,i}\)
in generation \(t\), the proposed displacement before boundary repair is
\begin{equation}
\begin{aligned}
\bar{\boldsymbol{\delta}}^{\mathrm{teach}}_{t,i}
={}& a_e(\mathbf{e}_t-\bar{\mathbf{x}}_{t,i})
    +a_c(\mathbf{c}_t-\bar{\mathbf{x}}_{t,i})
    +a_m\mathbf{v}_{t,i}+a_d\mathbf{d}_t \\
 &{}+\sigma_{t,i}\bigl(\mathbf{s}_t\odot\boldsymbol{\varepsilon}_{t,i}\bigr),
 \qquad \boldsymbol{\varepsilon}_{t,i}\sim\mathcal{N}(\mathbf{0},I_D).
\end{aligned}
\label{eq:teacher_proposal}
\end{equation}
The coefficients \(a_e\) and \(a_c\) weight the directions from the individual
to the elite center \(\mathbf{e}_t\) and the population mean
\(\mathbf{c}_t\). Given the teacher's elite fraction \(q\) and population
size \(N\), we compute \(\mathbf{e}_t\) as the mean position of all individuals
whose objective value is at or below the \(\lceil qN\rceil\)-th smallest
value, including ties. Over the teacher's history window, \(\mathbf{v}_{t,i}\)
is the individual's mean displacement weighted toward recent steps, and
\(\mathbf{d}_t\) is the population center's mean displacement per generation.
Both history terms are zero whenever the window contains no transition,
including at initialization. The coefficients \(a_m\) and \(a_d\) control how much of each motion carries
into the proposal. In the exploration term, \(\mathbf{s}_t\) contains the
population's coordinate-wise standard deviations with a positive floor,
\(\odot\) denotes element-wise multiplication, and \(\sigma_{t,i}\) scales
exploration according to the individual's rank. The teacher adds the sampled
displacement to the current position and repairs the candidate if it falls
outside the search domain.

\begin{table}[H]
\centering
\small
\caption{Teacher configuration parameters.}
\label{tab:teacher_parameters}
\renewcommand{\arraystretch}{1.08}
\begin{tabular}{@{}>{\raggedright\arraybackslash}p{0.16\linewidth}>{\raggedright\arraybackslash}p{0.43\linewidth}>{\raggedright\arraybackslash}p{0.34\linewidth}@{}}
\toprule
Parameter & Role & Search range \\
\midrule
$a_e$ & Attraction to the elite center & $[0,2]$ \\
$a_c$ & Attraction to or repulsion from the population center & $[-0.5,1]$ \\
$a_m,\ a_d$ & Individual motion and population drift & $[-0.5,1]$ each \\
$\sigma^{\mathrm{teach}}_0$ & Base relative exploration scale & $[0.005,2]$ \\
$a_r$ & Rank-dependent exploration coefficient & $[-1,1]$ \\
$q$ & Elite fraction & $[0.03,0.5]$ \\
$h$ & History window ($0$ uses all available history) & $\{0,1,3,5,10,20,50,100,200\}$ \\
\bottomrule
\end{tabular}
\end{table}

We sample and perturb the parameters in Table~\ref{tab:teacher_parameters}
and resample the history window to generate candidate configurations. After
removing duplicates, we screen the configurations under a reduced evaluation
budget and evaluate the strongest at the full budget. We then generate up to
16 local variants of the two highest-ranked newly generated configurations
and evaluate these variants before selecting the finalists.

We compare the finalists on ten matched runs at each of five dimensions
(\(10,30,50,70,100\)), using the same initial populations and evaluation
budgets. To measure performance, we score the improvement in the best objective
value relative to the initial spread of objective values, average the scores
within each dimension, and weight the five dimensions equally. We freeze
the configuration ranked first on the validation runs. In a separate
qualification step, we evaluate this configuration on ten fresh seeds per
dimension to determine whether the problem--teacher pair enters the eligible
pool.

\subsection{Coverage-Aware Trajectory Collection}
\label{app:corpus_selection}

After screening out near-duplicate landscapes and qualifying teachers on
their assigned problems, we obtain a pool \(\mathcal E\) of 130,338 eligible
problem--teacher pairs. Even distinct problems can concentrate in similar
regions of the landscape descriptor space. To select 50,000 problems with
broad coverage, we first choose pairs that represent the available structural
types, prioritizing rare types. These pairs form the initial set \(\mathcal S\).
Table~\ref{tab:corpus_descriptors} defines the three descriptor groups for
each pair \(p\). Let \(\boldsymbol{\phi}_g(p)\) denote its feature vector
for group \(g\).

\begin{table}[H]
\centering
\small
\caption{Descriptors for corpus selection.}
\label{tab:corpus_descriptors}
\renewcommand{\arraystretch}{1.08}
\begin{tabular}{@{}>{\raggedright\arraybackslash}p{0.17\linewidth}cc>{\raggedright\arraybackslash}p{0.54\linewidth}@{}}
\toprule
Group & Features ($m_g$) & Weight ($w_g$) & Description \\
\midrule
Landscape & 77 & $0.75$ & Landscape probes across seven dimensions (Appendix~\ref{app:problem_generation}) \\
Structure & 78 & $0.20$ & Family, operator, and root indicators, plus tree depth and leaf count scaled by their maxima (3 and 12) \\
Teacher & 8 & $0.05$ & Teacher continuous parameters scaled to $[0,1]$ and the history window encoded as $\log(1+h)/\log(201)$ \\
\bottomrule
\end{tabular}
\end{table}

We expand \(\mathcal S\) using the weighted distance and farthest-point rule
\begin{equation}
\begin{aligned}
d^2(p,q)
&=\sum_{g\in\{\mathrm{land},\,\mathrm{struct},\,\mathrm{teacher}\}}
  \frac{w_g}{m_g}
  \bigl\|\boldsymbol{\phi}_g(p)-\boldsymbol{\phi}_g(q)\bigr\|_2^2,\\
p_{\mathrm{next}}
&=\underset{p\in\mathcal E\setminus\mathcal S}{\arg\max}\;
  \min_{q\in\mathcal S}d(p,q).
\end{aligned}
\label{eq:corpus_selection}
\end{equation}
Dividing by \(m_g\) averages the squared differences within each group
before applying its weight \(w_g\). At each step, we add the pair
farthest from its nearest selected neighbor until the corpus contains
50,000 problems. Using only the landscape descriptors, the mean nearest-neighbor
RMS distance is 0.0906 in the selected set and 0.0808 in a random subset of
the same size from the eligible pool.

For each selected problem, we keep the teacher fixed across dimensions and
record one complete trajectory per independent run. Table~\ref{tab:pretraining_corpus}
gives the collection settings and the resulting corpus size.

\begin{table}[H]
\centering
\small
\caption{Trajectory collection and corpus size.}
\label{tab:pretraining_corpus}
\renewcommand{\arraystretch}{1.08}
\begin{tabular}{@{}lr@{}}
\toprule
Setting & Value \\
\midrule
Selected problems / configurations per problem & $50{,}000$ / $1$ \\
Trajectory-collection dimensions & $\{10,20,\ldots,100\}$ \\
Runs per problem--dimension pair & $10$ \\
Population size $N$ & $100$ \\
Function evaluations per run, including initialization & $10{,}000$ \\
States / population transitions per run & $100$ / $G=99$ \\
Complete trajectories & $5{,}000{,}000$ \\
Population transitions in the corpus & $495{,}000{,}000$ \\
\bottomrule
\end{tabular}
\end{table}

Equation~\ref{eq:teacher_proposal} gives the proposed displacement before
boundary repair. We evaluate the candidate at its final position after any
repair and compare its objective value with its parent's. If the candidate
is at least as good, it replaces the parent in the next population, and the
displacement from the parent to this final position supplies the supervision
target. Otherwise, the parent remains at the same position, and the rejected
proposal contributes no displacement loss. The recorded populations, objective
values, and acceptance indicators preserve these decisions in the trajectory.

%% file: sections/experiment_details.tex
\section{Experimental Details}
\label{app:experimental_protocol}

\subsection{Baselines}
\label{app:baseline_descriptions}

\textbf{Conventional optimizers.}
SHADE~\citep{tanabe2013shade} samples mutation and crossover parameters from a memory of settings that produced successful trials.
JADE~\citep{zhang2009jade} directs mutation toward a sampled high-ranking individual and adapts its parameters using successful trials.
SAHLPSO~\citep{tao2021sahlpso} assigns particles two learning roles and adapts how they draw information from other particles.
SaDE~\citep{qin2009sade} adjusts the probabilities of competing mutation strategies according to their recent success.
In jDE~\citep{brest2006jde}, each individual carries its own mutation and crossover parameters, which survive selection along with a successful trial.

\textbf{MetaBBO methods.}
GLEET~\citep{ma2024gleet} learns to adjust search parameters from the population state to regulate exploration and exploitation.
RLDE-AFL~\citep{guo2025rldeafl} uses reinforcement learning to configure differential evolution operators during the search.
DesignX~\citep{designx2025} constructs an optimizer by selecting and combining search modules.
LGA~\citep{lange2023lga} uses an outer evolutionary search to learn genetic operators across training problems.
LDE~\citep{sun2021lde} learns a policy that sets differential evolution parameters from observations of the current search.
RLEPSO~\citep{yin2022rlepso} uses reinforcement learning to control the update strategies of an ensemble particle swarm optimizer.
RLDAS~\citep{guo2024rldas} learns when to switch among optimization algorithms as a run progresses.
ABOM~\citep{wang2026abom} updates the parameters of its search operator online using populations evaluated on the target problem.

\textbf{Pre-trained optimization models.}
POM~\citep{li2024pom} learns a population update operator by optimizing its performance over training problems.
B2Opt~\citep{li2025b2opt} transforms a population through learned evolutionary operators to generate successive candidate solutions.
EvoTF~\citep{lange2024evotf} uses a Transformer to update the mean and scale of a shared search distribution from population history.
MetaDistill \citep{han2026metadistill} trains a student optimizer to match teacher population statistics; to maintain a consistent zero-shot evaluation protocol with fixed parameters across all pre-trained models, we evaluate its released BBOB-distilled POM checkpoint without test-time fine-tuning. For all
offline-trained baselines, we evaluate the official released checkpoints.

\textbf{Additional high-dimensional baselines.}
MRPSO~\citep{jiang2026mrpso} uses matrix-based particle updates and adapts the search roles assigned to particles.
MDG~\citep{ma2022mdg} probes interactions among variables to form subcomponents, which our DECC implementation optimizes with SaNSDE.
RMPSO~\citep{duan2026rmpso} uses random matrices to construct high-dimensional particle updates.
CBCCO \citep{jia2022cbcco} allocates search effort according to the contributions of interacting, potentially overlapping subcomponents; under the $100D$ evaluation budget at $D \ge 500$, its deterministic differential-grouping probes consume the budget prior to stochastic subcomponent evolution, yielding zero run-to-run variance.
LSMDE~\citep{fonseca2023lsmde} constructs a lower-dimensional search space from the population and applies differential evolution in that space.
SL-PSO-GS~\citep{cheng2014demonstrator} uses Gaussian sampling to select demonstrators from better-ranked particles in social learning PSO.
sDMS-PSO~\citep{liang2015sdmspso} periodically regroups particles into subswarms to change which particles exchange search information.

\subsection{Benchmark Suites and Application Tasks}
\label{app:benchmark_settings}

\textbf{Synthetic benchmarks.}
We evaluate the 24 noiseless BBOB functions~\citep{hansen2021coco} on \([-5,5]^D\) using the IOH implementation, at \(D=10,30,50,70,100\) in the main comparison and \(D=500,1000,5000\) in the high-dimensional comparison.
We use F1--F10 of CEC2020~\citep{yue2019cec2020} and F1--F12 of CEC2022~\citep{kumar2021cec2022} at \(D=20\), and F1--F29 of CEC2026~\citep{ban2025cec2026} at \(D=30\), with each suite's prescribed bounds.
CEC2013-LSGO~\citep{li2013cec2013lsgo} comprises 15 large-scale functions, with 905 variables for F13 and F14 and 1,000 for the others.

\textbf{UAV path planning.}
Each candidate specifies ten three-dimensional waypoints (\(D=30\)). These waypoints trace a flight path from the start to the destination. Moving a waypoint changes the length and direction of the adjoining segments and their clearance above the terrain.
We minimize the benchmark's weighted path cost within its coordinate-wise bounds~\citep{shehadeh2025uav} on 14 terrains (3, 5, 15, 23, 25, 27, 29, 31, 33, 35, 37, 41, 43, and 49) and report the lowest cost found.

\textbf{Continuous control.}
On nine simulated control tasks~\citep{freeman2021brax}, each candidate specifies the parameters of a fixed neural policy architecture within \([-5,5]^D\). At each time step, the policy maps observations to continuous actuator commands. The return accumulates rewards over the resulting motion, for example as a simulated arm reaches toward a target or a legged robot moves forward.
Each run evaluates 2,000 candidates by their mean return over three fixed search seeds.
We evaluate the selected policy on 100 separate test seeds and report its mean test return.

\clearpage
\subsection{Extending OFM to High Dimensions via Random Variable Grouping}
\label{app:highdim_ofm}

To apply OFM to large-scale optimization problems, we adopt random
variable grouping from cooperative coevolution \citep{yang2008coevolution}.
At each cycle, we decompose the decision variables into lower-dimensional
subcomponents and use the same frozen OFM checkpoint to evolve each
subcomponent in turn. The incumbent supplies the values of the remaining
variables, so selection within each subcomponent uses the original
objective evaluated on complete solutions. Regrouping at each cycle
allows interacting variables to be optimized together when they fall
into the same subcomponent.

\textbf{Population initialization and variable grouping.}
OFM supports up to \(D_{\max}=100\) decision variables per subproblem
(Appendix~\ref{app:tokenization_details}). For a \(D\)-dimensional problem,
we sample an initial population of \(N=100\) solutions uniformly within
the variable bounds and store them as the rows of \(P\). The best
evaluated initial solution becomes the incumbent \(\mathbf{x}^{\star}\).
At the start of each cycle, we randomly permute the \(D\) variable
indices and partition them into \(K=\lceil D/D_{\max}\rceil\) disjoint
groups of nearly equal size. We sort the variable indices within each
group and process the groups in order of their smallest index.

\textbf{Subcomponent evolution.}
For the active variable group \(I\), we form a complete trial solution
for each parent by combining its values \(P_{i,I}\) with the incumbent's
values outside \(I\):
\begin{equation}
    \mathbf{z}^{(i)}_{I}=P_{i,I},\qquad
    \mathbf{z}^{(i)}_{-I}=\mathbf{x}^{\star}_{-I},\qquad
    y_i=f(\mathbf{z}^{(i)}).
    \label{eq:highdim_context}
\end{equation}
We normalize the active variables to \([-1,1]\), pad and mask them to
width \(D_{\max}\), and feed the resulting subpopulation and its
objective values \(y_i\) to OFM. OFM generates one offspring per parent
using the displacement rule in Equation~\ref{eq:sample}. We apply
midpoint boundary repair, map the offspring variables back to their
original bounds, and evaluate each offspring with the same incumbent
values outside \(I\).

\textbf{Selection and evaluation budget.}
We select the \(N\) best individuals from the pooled parents and
offspring by their full-solution objective values and write their
active variable values back to \(P_{:,I}\). If the best trial solution
improves the incumbent, we replace \(\mathbf{x}^{\star}_I\) with its
values on \(I\) before processing the next group. The budget of \(100D\)
counts all initialization, parent, and offspring evaluations. If the
remaining budget covers only one batch, we evaluate the parents and
update the incumbent if a parent improves it.

\subsection{Relative Area Over the Convergence Curve}
\label{app:relative_aocc}

To aggregate anytime search performance across benchmark functions with
vastly different objective scales (Figures~\ref{fig:intro_training_scaling}
and~\ref{fig:scaling}), we use a scale-normalized variant of the area
over the convergence curve (relative AOCC). For a minimization problem $p$
with known global minimum $f_p^\star$ and an independent run $r$, let
$f_{p,r}^{\mathrm{best}}(k)$ denote the best objective value observed within
the first $k$ function evaluations (FEs). All evaluations, including those
used to initialize the population of size $N=100$, count toward the budget
$B=10{,}000$. We define the optimality gap at evaluation $k$ and normalize it
by a problem-specific initial reference scale $s_p$:
\begin{equation}
\begin{aligned}
e_{p,r}(k) &= \max\!\left\{f_{p,r}^{\mathrm{best}}(k) - f_p^\star,\, 0\right\}, \\
s_p &= \operatorname{median}_{r \in \mathcal{R}_{\mathrm{ref}}}\, e_{p,r}(N),
\end{aligned}
\label{eq:aocc_scale}
\end{equation}
where $\mathcal{R}_{\mathrm{ref}}$ is a fixed set of reference runs and
$e_{p,r}(N)$ measures the optimality gap immediately after evaluating the
initial population. Holding $s_p$ fixed across all methods, model sizes, and
training checkpoints places every optimizer on a common relative error scale
for problem $p$. Clipping the relative gap to six orders of magnitude below
$s_p$ gives the log-scaled anytime score:
\begin{equation}
\begin{aligned}
\hat{e}_{p,r}(k) &= \operatorname{clip}\!\left(\frac{e_{p,r}(k)}{s_p},\, 10^{-6},\, 1\right), \\
\mathrm{AOCC}_{\mathrm{rel}}(p, r) &= -\frac{1}{6B}\sum_{k=1}^{B}\log_{10}\hat{e}_{p,r}(k).
\end{aligned}
\label{eq:relative_aocc}
\end{equation}
The divisor $6$ normalizes the log-precision range $[-6, 0]$ corresponding to
the $10^{-6}$ target precision floor, mapping $\mathrm{AOCC}_{\mathrm{rel}}(p, r)$
into $[0, 1]$, where higher values reflect both faster early convergence and
lower final optimality gaps. Summary curves report run-averaged scores
aggregated via an equally weighted mean across BBOB, CEC2020, CEC2022, and
CEC2026.

%% file: sections/additional_results.tex
\section{Detailed Results}
\label{app:additional_results}

\raggedbottom
\input{tables/experiments_bbob}

\medskip
\input{tables/experiments_cec}

\medskip
\input{tables/experiments_uav}

\medskip
\input{tables/experiments_control}

\medskip
\input{tables/experiments_version_comparison}

\medskip
\input{tables/experiments_highdim}

%% file: tables/experiments_bbob.tex
\noindent\begin{minipage}{\linewidth}
\centering
\captionsetup{hypcap=false}
\captionof{table}{BBOB results at \(D=10\).}\label{tab:bbob_detail}
\scriptsize
\setlength{\tabcolsep}{1.15pt}
\setlength{\extrarowheight}{0.5pt}
\arrayrulecolor{OFMRule}
\begin{adjustbox}{max width=\linewidth}
\begin{tabular}{lccccccccccccccccc>{\columncolor{OFMOursBody}}c}
\toprule
Function & \cellcolor{OFMConventional}\textbf{SHADE} & \cellcolor{OFMConventional}\textbf{JADE} & \cellcolor{OFMConventional}\textbf{SAHLPSO} & \cellcolor{OFMConventional}\textbf{SaDE} & \cellcolor{OFMConventional}\textbf{jDE} & \cellcolor{OFMMetaBBO}\textbf{GLEET} & \cellcolor{OFMMetaBBO}\textbf{RLDE-AFL} & \cellcolor{OFMMetaBBO}\textbf{DesignX} & \cellcolor{OFMMetaBBO}\textbf{LGA} & \cellcolor{OFMMetaBBO}\textbf{LDE} & \cellcolor{OFMMetaBBO}\textbf{RLEPSO} & \cellcolor{OFMMetaBBO}\textbf{RLDAS} & \cellcolor{OFMMetaBBO}\textbf{ABOM} & \cellcolor{OFMPretrained}\textbf{POM} & \cellcolor{OFMPretrained}\textbf{B2Opt} & \cellcolor{OFMPretrained}\textbf{EvoTF} & \cellcolor{OFMPretrained}\textbf{MetaDistill} & \cellcolor{OFMOursHeader}\textbf{OFM} \\
\midrule
F1 & \shortstack{7.95e+01\\(1.94e-06)} & \shortstack{7.95e+01\\(1.28e-08)} & \shortstack{8.26e+01\\(1.49e+00)} & \shortstack{7.95e+01\\(5.84e-08)} & \shortstack{7.95e+01\\(3.98e-04)} & \shortstack{7.95e+01\\(2.58e-05)} & \shortstack{7.95e+01\\(3.32e-06)} & \shortstack{7.95e+01\\(9.29e-02)} & \shortstack{9.01e+01\\(8.73e+00)} & \shortstack{7.95e+01\\(4.25e-04)} & \shortstack{\textbf{7.95e+01}\\(1.00e-08)} & \shortstack{7.95e+01\\(2.06e-06)} & \shortstack{7.95e+01\\(6.50e-02)} & \shortstack{7.95e+01\\(1.49e-02)} & \shortstack{8.03e+01\\(4.02e-01)} & \shortstack{7.95e+01\\(9.34e-04)} & \shortstack{8.99e+01\\(2.71e+00)} & \shortstack{7.95e+01\\(7.08e-07)} \\
\bottomrule
\end{tabular}
\end{adjustbox}
\end{minipage}\par

\medskip
\noindent\begin{minipage}{\linewidth}
\centering
\captionsetup{hypcap=false}
\captionof{table}{BBOB results at \(D=30\).}\label{tab:bbob_d30_detail}
\scriptsize
\setlength{\tabcolsep}{1.15pt}
\setlength{\extrarowheight}{0.5pt}
\arrayrulecolor{OFMRule}
\begin{adjustbox}{max width=\linewidth}
\begin{tabular}{lccccccccccccccccc>{\columncolor{OFMOursBody}}c}
\toprule
Function & \cellcolor{OFMConventional}\textbf{SHADE} & \cellcolor{OFMConventional}\textbf{JADE} & \cellcolor{OFMConventional}\textbf{SAHLPSO} & \cellcolor{OFMConventional}\textbf{SaDE} & \cellcolor{OFMConventional}\textbf{jDE} & \cellcolor{OFMMetaBBO}\textbf{GLEET} & \cellcolor{OFMMetaBBO}\textbf{RLDE-AFL} & \cellcolor{OFMMetaBBO}\textbf{DesignX} & \cellcolor{OFMMetaBBO}\textbf{LGA} & \cellcolor{OFMMetaBBO}\textbf{LDE} & \cellcolor{OFMMetaBBO}\textbf{RLEPSO} & \cellcolor{OFMMetaBBO}\textbf{RLDAS} & \cellcolor{OFMMetaBBO}\textbf{ABOM} & \cellcolor{OFMPretrained}\textbf{POM} & \cellcolor{OFMPretrained}\textbf{B2Opt} & \cellcolor{OFMPretrained}\textbf{EvoTF} & \cellcolor{OFMPretrained}\textbf{MetaDistill} & \cellcolor{OFMOursHeader}\textbf{OFM} \\
\midrule
F1 & \shortstack{7.95e+01\\(2.48e-03)} & \shortstack{7.95e+01\\(5.11e-04)} & \shortstack{1.28e+02\\(1.83e+01)} & \shortstack{7.96e+01\\(4.49e-02)} & \shortstack{8.16e+01\\(4.83e-01)} & \shortstack{8.01e+01\\(1.25e+00)} & \shortstack{8.08e+01\\(9.58e-01)} & \shortstack{9.11e+01\\(9.50e+00)} & \shortstack{2.07e+02\\(4.27e+01)} & \shortstack{8.01e+01\\(1.03e-01)} & \shortstack{7.95e+01\\(1.37e-02)} & \shortstack{7.98e+01\\(2.75e-01)} & \shortstack{8.12e+01\\(8.54e-01)} & \shortstack{8.44e+01\\(1.99e+00)} & \shortstack{8.80e+01\\(2.38e+00)} & \shortstack{8.18e+01\\(3.96e-01)} & \shortstack{1.85e+02\\(7.34e+00)} & \shortstack{\textbf{7.95e+01}\\(9.77e-07)} \\
\bottomrule
\end{tabular}
\end{adjustbox}
\end{minipage}\par

\medskip
\noindent\begin{minipage}{\linewidth}
\centering
\captionsetup{hypcap=false}
\captionof{table}{BBOB results at \(D=50\).}\label{tab:bbob_d50_detail}
\scriptsize
\setlength{\tabcolsep}{1.15pt}
\setlength{\extrarowheight}{0.5pt}
\arrayrulecolor{OFMRule}
\begin{adjustbox}{max width=\linewidth}
\begin{tabular}{lccccccccccccccccc>{\columncolor{OFMOursBody}}c}
\toprule
Function & \cellcolor{OFMConventional}\textbf{SHADE} & \cellcolor{OFMConventional}\textbf{JADE} & \cellcolor{OFMConventional}\textbf{SAHLPSO} & \cellcolor{OFMConventional}\textbf{SaDE} & \cellcolor{OFMConventional}\textbf{jDE} & \cellcolor{OFMMetaBBO}\textbf{GLEET} & \cellcolor{OFMMetaBBO}\textbf{RLDE-AFL} & \cellcolor{OFMMetaBBO}\textbf{DesignX} & \cellcolor{OFMMetaBBO}\textbf{LGA} & \cellcolor{OFMMetaBBO}\textbf{LDE} & \cellcolor{OFMMetaBBO}\textbf{RLEPSO} & \cellcolor{OFMMetaBBO}\textbf{RLDAS} & \cellcolor{OFMMetaBBO}\textbf{ABOM} & \cellcolor{OFMPretrained}\textbf{POM} & \cellcolor{OFMPretrained}\textbf{B2Opt} & \cellcolor{OFMPretrained}\textbf{EvoTF} & \cellcolor{OFMPretrained}\textbf{MetaDistill} & \cellcolor{OFMOursHeader}\textbf{OFM} \\
\midrule
F1 & \shortstack{7.97e+01\\(2.61e-02)} & \shortstack{7.96e+01\\(5.62e-02)} & \shortstack{2.17e+02\\(2.23e+01)} & \shortstack{8.23e+01\\(8.38e-01)} & \shortstack{9.63e+01\\(3.08e+00)} & \shortstack{8.36e+01\\(2.03e+00)} & \shortstack{9.62e+01\\(6.15e+00)} & \shortstack{1.15e+02\\(1.58e+01)} & \shortstack{3.77e+02\\(6.80e+01)} & \shortstack{8.45e+01\\(8.66e-01)} & \shortstack{8.10e+01\\(6.83e-01)} & \shortstack{8.40e+01\\(2.29e+00)} & \shortstack{9.17e+01\\(3.80e+00)} & \shortstack{9.99e+01\\(6.33e+00)} & \shortstack{1.01e+02\\(5.63e+00)} & \shortstack{8.88e+01\\(1.17e+00)} & \shortstack{2.82e+02\\(1.13e+01)} & \shortstack{\textbf{7.95e+01}\\(1.99e-05)} \\
\bottomrule
\end{tabular}
\end{adjustbox}
\end{minipage}\par

\medskip
\noindent\begin{minipage}{\linewidth}
\centering
\captionsetup{hypcap=false}
\captionof{table}{BBOB results at \(D=70\).}\label{tab:bbob_d70_detail}
\scriptsize
\setlength{\tabcolsep}{1.15pt}
\setlength{\extrarowheight}{0.5pt}
\arrayrulecolor{OFMRule}
\begin{adjustbox}{max width=\linewidth}
\begin{tabular}{lccccccccccccccccc>{\columncolor{OFMOursBody}}c}
\toprule
Function & \cellcolor{OFMConventional}\textbf{SHADE} & \cellcolor{OFMConventional}\textbf{JADE} & \cellcolor{OFMConventional}\textbf{SAHLPSO} & \cellcolor{OFMConventional}\textbf{SaDE} & \cellcolor{OFMConventional}\textbf{jDE} & \cellcolor{OFMMetaBBO}\textbf{GLEET} & \cellcolor{OFMMetaBBO}\textbf{RLDE-AFL} & \cellcolor{OFMMetaBBO}\textbf{DesignX} & \cellcolor{OFMMetaBBO}\textbf{LGA} & \cellcolor{OFMMetaBBO}\textbf{LDE} & \cellcolor{OFMMetaBBO}\textbf{RLEPSO} & \cellcolor{OFMMetaBBO}\textbf{RLDAS} & \cellcolor{OFMMetaBBO}\textbf{ABOM} & \cellcolor{OFMPretrained}\textbf{POM} & \cellcolor{OFMPretrained}\textbf{B2Opt} & \cellcolor{OFMPretrained}\textbf{EvoTF} & \cellcolor{OFMPretrained}\textbf{MetaDistill} & \cellcolor{OFMOursHeader}\textbf{OFM} \\
\midrule
F1 & \shortstack{8.04e+01\\(2.41e-01)} & \shortstack{8.10e+01\\(6.30e-01)} & \shortstack{3.20e+02\\(3.14e+01)} & \shortstack{9.57e+01\\(4.37e+00)} & \shortstack{1.26e+02\\(8.14e+00)} & \shortstack{9.19e+01\\(2.26e+00)} & \shortstack{1.34e+02\\(1.49e+01)} & \shortstack{1.71e+02\\(2.61e+01)} & \shortstack{5.04e+02\\(1.32e+02)} & \shortstack{9.61e+01\\(2.24e+00)} & \shortstack{8.77e+01\\(2.34e+00)} & \shortstack{9.62e+01\\(3.39e+00)} & \shortstack{1.20e+02\\(6.61e+00)} & \shortstack{1.27e+02\\(1.05e+01)} & \shortstack{1.14e+02\\(3.68e+00)} & \shortstack{9.97e+01\\(1.39e+00)} & \shortstack{3.77e+02\\(1.23e+01)} & \shortstack{\textbf{7.95e+01}\\(8.48e-05)} \\
\bottomrule
\end{tabular}
\end{adjustbox}
\end{minipage}\par

\medskip
\noindent\begin{minipage}{\linewidth}
\centering
\captionsetup{hypcap=false}
\captionof{table}{BBOB results at \(D=100\).}\label{tab:bbob_d100_detail}
\scriptsize
\setlength{\tabcolsep}{1.15pt}
\setlength{\extrarowheight}{0.5pt}
\arrayrulecolor{OFMRule}
\begin{adjustbox}{max width=\linewidth}
\begin{tabular}{lccccccccccccccccc>{\columncolor{OFMOursBody}}c}
\toprule
Function & \cellcolor{OFMConventional}\textbf{SHADE} & \cellcolor{OFMConventional}\textbf{JADE} & \cellcolor{OFMConventional}\textbf{SAHLPSO} & \cellcolor{OFMConventional}\textbf{SaDE} & \cellcolor{OFMConventional}\textbf{jDE} & \cellcolor{OFMMetaBBO}\textbf{GLEET} & \cellcolor{OFMMetaBBO}\textbf{RLDE-AFL} & \cellcolor{OFMMetaBBO}\textbf{DesignX} & \cellcolor{OFMMetaBBO}\textbf{LGA} & \cellcolor{OFMMetaBBO}\textbf{LDE} & \cellcolor{OFMMetaBBO}\textbf{RLEPSO} & \cellcolor{OFMMetaBBO}\textbf{RLDAS} & \cellcolor{OFMMetaBBO}\textbf{ABOM} & \cellcolor{OFMPretrained}\textbf{POM} & \cellcolor{OFMPretrained}\textbf{B2Opt} & \cellcolor{OFMPretrained}\textbf{EvoTF} & \cellcolor{OFMPretrained}\textbf{MetaDistill} & \cellcolor{OFMOursHeader}\textbf{OFM} \\
\midrule
F1 & \shortstack{8.46e+01\\(1.09e+00)} & \shortstack{9.11e+01\\(2.84e+00)} & \shortstack{4.91e+02\\(3.31e+01)} & \shortstack{1.39e+02\\(7.23e+00)} & \shortstack{1.93e+02\\(1.25e+01)} & \shortstack{1.19e+02\\(7.13e+00)} & \shortstack{2.12e+02\\(1.74e+01)} & \shortstack{3.09e+02\\(1.20e+02)} & \shortstack{7.69e+02\\(1.30e+02)} & \shortstack{1.31e+02\\(6.15e+00)} & \shortstack{1.13e+02\\(6.04e+00)} & \shortstack{1.37e+02\\(1.02e+01)} & \shortstack{1.82e+02\\(2.15e+01)} & \shortstack{1.81e+02\\(1.84e+01)} & \shortstack{1.41e+02\\(8.93e+00)} & \shortstack{1.22e+02\\(4.11e+00)} & \shortstack{5.33e+02\\(8.47e+00)} & \shortstack{\textbf{7.95e+01}\\(1.31e-02)} \\
\bottomrule
\end{tabular}
\end{adjustbox}
\end{minipage}\par

%% file: tables/experiments_cec.tex
\noindent\begin{minipage}{\linewidth}
\centering
\captionsetup{hypcap=false}
\captionof{table}{CEC2020 results at \(D=20\).}\label{tab:cec_detail}
\scriptsize
\setlength{\tabcolsep}{1.15pt}
\setlength{\extrarowheight}{0.5pt}
\arrayrulecolor{OFMRule}
\begin{adjustbox}{max width=\linewidth}
\begin{tabular}{lccccccccccccccccc>{\columncolor{OFMOursBody}}c}
\toprule
Function & \cellcolor{OFMConventional}\textbf{SHADE} & \cellcolor{OFMConventional}\textbf{JADE} & \cellcolor{OFMConventional}\textbf{SAHLPSO} & \cellcolor{OFMConventional}\textbf{SaDE} & \cellcolor{OFMConventional}\textbf{jDE} & \cellcolor{OFMMetaBBO}\textbf{GLEET} & \cellcolor{OFMMetaBBO}\textbf{RLDE-AFL} & \cellcolor{OFMMetaBBO}\textbf{DesignX} & \cellcolor{OFMMetaBBO}\textbf{LGA} & \cellcolor{OFMMetaBBO}\textbf{LDE} & \cellcolor{OFMMetaBBO}\textbf{RLEPSO} & \cellcolor{OFMMetaBBO}\textbf{RLDAS} & \cellcolor{OFMMetaBBO}\textbf{ABOM} & \cellcolor{OFMPretrained}\textbf{POM} & \cellcolor{OFMPretrained}\textbf{B2Opt} & \cellcolor{OFMPretrained}\textbf{EvoTF} & \cellcolor{OFMPretrained}\textbf{MetaDistill} & \cellcolor{OFMOursHeader}\textbf{OFM} \\
\midrule
F1 & \shortstack{2.03e+06\\(8.48e+05)} & \shortstack{1.04e+05\\(7.81e+04)} & \shortstack{1.07e+09\\(1.09e+09)} & \shortstack{1.13e+06\\(8.86e+05)} & \shortstack{1.51e+08\\(4.53e+07)} & \shortstack{6.44e+06\\(3.74e+06)} & \shortstack{2.82e+07\\(3.71e+07)} & \shortstack{1.15e+09\\(6.12e+08)} & \shortstack{4.39e+10\\(1.32e+10)} & \shortstack{4.48e+07\\(1.18e+07)} & \shortstack{3.23e+05\\(2.14e+05)} & \shortstack{1.55e+09\\(3.53e+09)} & \shortstack{1.18e+07\\(5.70e+06)} & \shortstack{1.64e+09\\(1.11e+09)} & \shortstack{6.13e+09\\(4.00e+09)} & \shortstack{2.62e+08\\(1.94e+08)} & \shortstack{3.19e+10\\(3.34e+09)} & \shortstack{\textbf{2.02e+03}\\(7.72e+02)} \\
\bottomrule
\end{tabular}
\end{adjustbox}
\end{minipage}\par

\medskip
\noindent\begin{minipage}{\linewidth}
\centering
\captionsetup{hypcap=false}
\captionof{table}{CEC2022 results at \(D=20\).}\label{tab:cec2022_d20_detail}
\scriptsize
\setlength{\tabcolsep}{1.15pt}
\setlength{\extrarowheight}{0.5pt}
\arrayrulecolor{OFMRule}
\begin{adjustbox}{max width=\linewidth}
\begin{tabular}{lccccccccccccccccc>{\columncolor{OFMOursBody}}c}
\toprule
Function & \cellcolor{OFMConventional}\textbf{SHADE} & \cellcolor{OFMConventional}\textbf{JADE} & \cellcolor{OFMConventional}\textbf{SAHLPSO} & \cellcolor{OFMConventional}\textbf{SaDE} & \cellcolor{OFMConventional}\textbf{jDE} & \cellcolor{OFMMetaBBO}\textbf{GLEET} & \cellcolor{OFMMetaBBO}\textbf{RLDE-AFL} & \cellcolor{OFMMetaBBO}\textbf{DesignX} & \cellcolor{OFMMetaBBO}\textbf{LGA} & \cellcolor{OFMMetaBBO}\textbf{LDE} & \cellcolor{OFMMetaBBO}\textbf{RLEPSO} & \cellcolor{OFMMetaBBO}\textbf{RLDAS} & \cellcolor{OFMMetaBBO}\textbf{ABOM} & \cellcolor{OFMPretrained}\textbf{POM} & \cellcolor{OFMPretrained}\textbf{B2Opt} & \cellcolor{OFMPretrained}\textbf{EvoTF} & \cellcolor{OFMPretrained}\textbf{MetaDistill} & \cellcolor{OFMOursHeader}\textbf{OFM} \\
\midrule
F1 & \shortstack{2.65e+04\\(4.54e+03)} & \shortstack{2.14e+04\\(7.35e+03)} & \shortstack{2.45e+04\\(9.28e+03)} & \shortstack{1.41e+04\\(3.05e+03)} & \shortstack{4.39e+04\\(8.14e+03)} & \shortstack{\textbf{2.90e+03}\\(1.55e+03)} & \shortstack{1.02e+04\\(6.76e+03)} & \shortstack{1.56e+04\\(1.08e+04)} & \shortstack{1.43e+07\\(6.20e+07)} & \shortstack{2.86e+04\\(5.11e+03)} & \shortstack{8.54e+03\\(3.80e+03)} & \shortstack{1.85e+04\\(1.00e+04)} & \shortstack{4.41e+04\\(7.85e+03)} & \shortstack{2.39e+04\\(5.38e+03)} & \shortstack{3.04e+04\\(8.65e+03)} & \shortstack{7.04e+04\\(2.16e+04)} & \shortstack{2.48e+04\\(1.59e+03)} & \shortstack{5.76e+03\\(2.30e+03)} \\
\bottomrule
\end{tabular}
\end{adjustbox}
\end{minipage}\par

\medskip
\noindent\begin{minipage}{\linewidth}
\centering
\captionsetup{hypcap=false}
\captionof{table}{CEC2026 results at \(D=30\).}\label{tab:cec2026_d30_detail}
\scriptsize
\setlength{\tabcolsep}{1.15pt}
\setlength{\extrarowheight}{0.5pt}
\arrayrulecolor{OFMRule}
\begin{adjustbox}{max width=\linewidth}
\begin{tabular}{lccccccccccccccccc>{\columncolor{OFMOursBody}}c}
\toprule
Function & \cellcolor{OFMConventional}\textbf{SHADE} & \cellcolor{OFMConventional}\textbf{JADE} & \cellcolor{OFMConventional}\textbf{SAHLPSO} & \cellcolor{OFMConventional}\textbf{SaDE} & \cellcolor{OFMConventional}\textbf{jDE} & \cellcolor{OFMMetaBBO}\textbf{GLEET} & \cellcolor{OFMMetaBBO}\textbf{RLDE-AFL} & \cellcolor{OFMMetaBBO}\textbf{DesignX} & \cellcolor{OFMMetaBBO}\textbf{LGA} & \cellcolor{OFMMetaBBO}\textbf{LDE} & \cellcolor{OFMMetaBBO}\textbf{RLEPSO} & \cellcolor{OFMMetaBBO}\textbf{RLDAS} & \cellcolor{OFMMetaBBO}\textbf{ABOM} & \cellcolor{OFMPretrained}\textbf{POM} & \cellcolor{OFMPretrained}\textbf{B2Opt} & \cellcolor{OFMPretrained}\textbf{EvoTF} & \cellcolor{OFMPretrained}\textbf{MetaDistill} & \cellcolor{OFMOursHeader}\textbf{OFM} \\
\midrule
F1 & \shortstack{1.45e+07\\(3.07e+06)} & \shortstack{1.30e+06\\(5.88e+05)} & \shortstack{4.58e+09\\(3.29e+09)} & \shortstack{6.02e+07\\(2.60e+07)} & \shortstack{1.58e+09\\(4.65e+08)} & \shortstack{3.59e+08\\(6.40e+08)} & \shortstack{7.01e+08\\(4.82e+08)} & \shortstack{6.00e+09\\(4.82e+09)} & \shortstack{1.08e+11\\(2.62e+10)} & \shortstack{3.77e+08\\(6.65e+07)} & \shortstack{3.43e+07\\(2.64e+07)} & \shortstack{5.02e+09\\(2.71e+09)} & \shortstack{9.75e+07\\(3.05e+07)} & \shortstack{4.99e+09\\(1.81e+09)} & \shortstack{1.19e+10\\(4.83e+09)} & \shortstack{1.93e+09\\(8.41e+08)} & \shortstack{5.56e+10\\(4.83e+09)} & \shortstack{\textbf{6.28e+03}\\(2.69e+03)} \\
\bottomrule
\end{tabular}
\end{adjustbox}
\end{minipage}\par

%% file: tables/experiments_uav.tex
\noindent\begin{minipage}{\linewidth}
\centering
\captionsetup{hypcap=false}
\captionof{table}{UAV path planning results at \(D=30\).}\label{tab:uav_detail}
\scriptsize
\setlength{\tabcolsep}{1.15pt}
\setlength{\extrarowheight}{0.5pt}
\arrayrulecolor{OFMRule}
\begin{adjustbox}{max width=\linewidth}
\begin{tabular}{lccccccccccccccccc>{\columncolor{OFMOursBody}}c}
\toprule
Terrain ID & \cellcolor{OFMConventional}\textbf{SHADE} & \cellcolor{OFMConventional}\textbf{JADE} & \cellcolor{OFMConventional}\textbf{SAHLPSO} & \cellcolor{OFMConventional}\textbf{SaDE} & \cellcolor{OFMConventional}\textbf{jDE} & \cellcolor{OFMMetaBBO}\textbf{GLEET} & \cellcolor{OFMMetaBBO}\textbf{RLDE-AFL} & \cellcolor{OFMMetaBBO}\textbf{DesignX} & \cellcolor{OFMMetaBBO}\textbf{LGA} & \cellcolor{OFMMetaBBO}\textbf{LDE} & \cellcolor{OFMMetaBBO}\textbf{RLEPSO} & \cellcolor{OFMMetaBBO}\textbf{RLDAS} & \cellcolor{OFMMetaBBO}\textbf{ABOM} & \cellcolor{OFMPretrained}\textbf{POM} & \cellcolor{OFMPretrained}\textbf{B2Opt} & \cellcolor{OFMPretrained}\textbf{EvoTF} & \cellcolor{OFMPretrained}\textbf{MetaDistill} & \cellcolor{OFMOursHeader}\textbf{OFM} \\
\midrule
3 & \shortstack{1.06e+04\\(2.69e+03)} & \shortstack{1.04e+04\\(2.67e+03)} & \shortstack{1.52e+04\\(5.97e+03)} & \shortstack{1.16e+04\\(3.52e+03)} & \shortstack{1.37e+04\\(3.44e+03)} & \shortstack{1.25e+04\\(4.92e+03)} & \shortstack{1.25e+04\\(4.11e+03)} & \shortstack{1.00e+04\\(2.88e+03)} & \shortstack{1.61e+04\\(3.80e+03)} & \shortstack{1.17e+04\\(3.57e+03)} & \shortstack{1.21e+04\\(5.10e+03)} & \shortstack{1.60e+04\\(5.26e+03)} & \shortstack{1.54e+04\\(3.71e+03)} & \shortstack{\textbf{8.98e+03}\\(3.36e+03)} & \shortstack{1.75e+04\\(6.95e+03)} & \shortstack{1.92e+04\\(2.83e+03)} & \shortstack{2.17e+04\\(5.55e+03)} & \shortstack{1.17e+04\\(4.79e+03)} \\
\bottomrule
\end{tabular}
\end{adjustbox}
\end{minipage}\par

%% file: tables/experiments_control.tex
\noindent\begin{minipage}{\linewidth}
\centering
\captionsetup{hypcap=false}
\captionof{table}{Continuous control results at \(D=25\)--\(100\).}\label{tab:control_detail}
\scriptsize
\setlength{\tabcolsep}{1.15pt}
\setlength{\extrarowheight}{0.5pt}
\arrayrulecolor{OFMRule}
\begin{adjustbox}{max width=\linewidth}
\begin{tabular}{lcccccccccccccccccc>{\columncolor{OFMOursBody}}c}
\toprule
Task & \(D\) & \cellcolor{OFMConventional}\textbf{SHADE} & \cellcolor{OFMConventional}\textbf{JADE} & \cellcolor{OFMConventional}\textbf{SAHLPSO} & \cellcolor{OFMConventional}\textbf{SaDE} & \cellcolor{OFMConventional}\textbf{jDE} & \cellcolor{OFMMetaBBO}\textbf{GLEET} & \cellcolor{OFMMetaBBO}\textbf{RLDE-AFL} & \cellcolor{OFMMetaBBO}\textbf{DesignX} & \cellcolor{OFMMetaBBO}\textbf{LGA} & \cellcolor{OFMMetaBBO}\textbf{LDE} & \cellcolor{OFMMetaBBO}\textbf{RLEPSO} & \cellcolor{OFMMetaBBO}\textbf{RLDAS} & \cellcolor{OFMMetaBBO}\textbf{ABOM} & \cellcolor{OFMPretrained}\textbf{POM} & \cellcolor{OFMPretrained}\textbf{B2Opt} & \cellcolor{OFMPretrained}\textbf{EvoTF} & \cellcolor{OFMPretrained}\textbf{MetaDistill} & \cellcolor{OFMOursHeader}\textbf{OFM} \\
\midrule
Inverted Pendulum & 25 & \shortstack{3.23e+02\\(3.21e+02)} & \shortstack{5.07e+02\\(3.87e+02)} & \shortstack{6.75e+02\\(3.98e+02)} & \shortstack{4.35e+02\\(3.68e+02)} & \shortstack{1.62e+02\\(2.19e+02)} & \shortstack{8.16e+02\\(3.25e+02)} & \shortstack{6.85e+02\\(3.78e+02)} & \shortstack{2.84e+02\\(3.45e+02)} & \shortstack{2.01e+02\\(3.06e+02)} & \shortstack{2.54e+02\\(2.88e+02)} & \shortstack{8.01e+02\\(3.56e+02)} & \shortstack{3.52e+02\\(3.54e+02)} & \shortstack{1.86e+02\\(2.46e+02)} & \shortstack{8.79e+02\\(2.57e+02)} & \shortstack{2.54e+02\\(3.33e+02)} & \shortstack{3.55e+02\\(3.95e+02)} & \shortstack{7.37e+02\\(3.91e+02)} & \shortstack{\textbf{8.92e+02}\\(2.66e+02)} \\
\bottomrule
\end{tabular}
\end{adjustbox}
\end{minipage}\par

%% file: tables/experiments_version_comparison.tex
\noindent\begin{minipage}{\linewidth}
\centering
\captionsetup{hypcap=false}
\captionof{table}{OFM (pre-trained) and OFM on UAV path planning and continuous control.}\label{tab:version_comparison_applications}
\scriptsize
\setlength{\tabcolsep}{2.5pt}
\setlength{\extrarowheight}{0.5pt}
\arrayrulecolor{OFMRule}
\begin{adjustbox}{max width=\linewidth}
\begin{tabular}{lr>{\columncolor{OFMOursBody}}r@{\qquad}lrr>{\columncolor{OFMOursBody}}r}
\toprule
\rowcolor{OFMSectionGray}
\multicolumn{3}{c}{\textbf{UAV} (\(D=30\))} & \multicolumn{4}{c}{\textbf{Continuous control}} \\
\cmidrule(lr){1-3}\cmidrule(lr){4-7}
\textbf{Terrain ID} & \cellcolor{OFMConventional}\textbf{OFM (pre-trained)} & \cellcolor{OFMOursHeader}\textbf{OFM} & \textbf{Task} & \(D\) & \cellcolor{OFMConventional}\textbf{OFM (pre-trained)} & \cellcolor{OFMOursHeader}\textbf{OFM} \\
\midrule
3 & \textbf{10714}\,(4.43e+03) & 11735\,(4.79e+03) & Inverted Pendulum & 25 & 757.64\,(3.51e+02) & \textbf{892.12}\,(2.66e+02) \\
5 & 5750.8\,(1.80e+02) & \textbf{5566.8}\,(9.09e+01) & Inverted Double Pendulum & 41 & 1220.3\,(4.96e+02) & \textbf{1606.4}\,(8.94e+02) \\
15 & \textbf{6560.4}\,(6.14e+02) & 6937.7\,(1.33e+03) & Reacher & 44 & \textbf{-117.6}\,(9.92e+00) & -118.35\,(1.17e+01) \\
23 & 6036.4\,(2.71e+02) & \textbf{5975.8}\,(2.46e+02) & Swimmer & 46 & 323.12\,(5.36e+01) & \textbf{353.67}\,(1.20e+01) \\
25 & \textbf{8686.1}\,(2.89e+03) & 9378.1\,(3.65e+03) & Hopper & 48 & \textbf{1040.9}\,(1.74e+02) & 1032.6\,(5.86e+01) \\
27 & \textbf{17916}\,(5.11e+03) & 21752\,(7.20e+03) & HalfCheetah & 78 & 4302.8\,(5.25e+02) & \textbf{4513.6}\,(6.29e+02) \\
\bottomrule
\end{tabular}
\end{adjustbox}
\end{minipage}\par

\medskip
\noindent\begin{minipage}{\linewidth}
\centering
\captionsetup{hypcap=false}
\captionof{table}{OFM (pre-trained) and OFM on BBOB.}\label{tab:version_comparison_bbob}
\scriptsize
\setlength{\tabcolsep}{2.5pt}
\setlength{\extrarowheight}{1pt}
\arrayrulecolor{OFMRule}
\begin{adjustbox}{max width=\linewidth}
\begin{tabular}{lr>{\columncolor{OFMOursBody}}rr>{\columncolor{OFMOursBody}}rr>{\columncolor{OFMOursBody}}rr>{\columncolor{OFMOursBody}}rr>{\columncolor{OFMOursBody}}r}
\toprule
\rowcolor{OFMSectionGray}
 & \multicolumn{2}{c}{\(D=10\)} & \multicolumn{2}{c}{\(D=30\)} & \multicolumn{2}{c}{\(D=50\)} & \multicolumn{2}{c}{\(D=70\)} & \multicolumn{2}{c}{\(D=100\)} \\
\cmidrule(lr){2-3} \cmidrule(lr){4-5} \cmidrule(lr){6-7} \cmidrule(lr){8-9} \cmidrule(lr){10-11}
\textbf{Function} & \cellcolor{OFMConventional}\textbf{OFM (pre-trained)} & \cellcolor{OFMOursHeader}\textbf{OFM} & \cellcolor{OFMConventional}\textbf{OFM (pre-trained)} & \cellcolor{OFMOursHeader}\textbf{OFM} & \cellcolor{OFMConventional}\textbf{OFM (pre-trained)} & \cellcolor{OFMOursHeader}\textbf{OFM} & \cellcolor{OFMConventional}\textbf{OFM (pre-trained)} & \cellcolor{OFMOursHeader}\textbf{OFM} & \cellcolor{OFMConventional}\textbf{OFM (pre-trained)} & \cellcolor{OFMOursHeader}\textbf{OFM} \\
\midrule
F1 & 79.48\,(5.62e-07) & \textbf{79.48}\,(7.08e-07) & 79.48\,(9.77e-06) & \textbf{79.48}\,(9.77e-07) & 79.481\,(7.20e-05) & \textbf{79.48}\,(1.99e-05) & 79.482\,(2.54e-04) & \textbf{79.481}\,(8.48e-05) & 79.617\,(7.72e-02) & \textbf{79.497}\,(1.31e-02) \\
F2 & -183.15\,(4.41e+01) & \textbf{-200.62}\,(8.24e+00) & 381.29\,(2.53e+02) & \textbf{164.67}\,(1.95e+02) & 12872\,(5.67e+03) & \textbf{2289.2}\,(1.06e+03) & 8509.7\,(5.02e+03) & \textbf{5217.7}\,(1.74e+03) & 66582\,(1.30e+05) & \textbf{10490}\,(3.68e+03) \\
F3 & -456.56\,(2.65e+00) & \textbf{-457.25}\,(2.16e+00) & -421.89\,(3.12e+01) & \textbf{-426.2}\,(9.96e+00) & \textbf{-362.15}\,(3.17e+01) & -360.27\,(2.82e+01) & -239.73\,(1.32e+02) & \textbf{-253.07}\,(5.37e+01) & 130.64\,(2.28e+02) & \textbf{-54.739}\,(6.20e+01) \\
\bottomrule
\end{tabular}
\end{adjustbox}
\end{minipage}\par

\medskip
\noindent\begin{minipage}{\linewidth}
\centering
\captionsetup{hypcap=false}
\captionof{table}{OFM (pre-trained) and OFM on CEC2020, CEC2022, and CEC2026.}
\label{tab:version_comparison_cec}
\scriptsize
\setlength{\tabcolsep}{2.5pt}
\setlength{\extrarowheight}{0.5pt}
\arrayrulecolor{OFMRule}
\begin{adjustbox}{max width=\linewidth}
\begin{tabular}{lr>{\columncolor{OFMOursBody}}rr>{\columncolor{OFMOursBody}}rr>{\columncolor{OFMOursBody}}r}
\toprule
\rowcolor{OFMSectionGray}
 & \multicolumn{2}{c}{\textbf{CEC2020} (\(D=20\))} & \multicolumn{2}{c}{\textbf{CEC2022} (\(D=20\))} & \multicolumn{2}{c}{\textbf{CEC2026} (\(D=30\))} \\
\cmidrule(lr){2-3} \cmidrule(lr){4-5} \cmidrule(lr){6-7}
\textbf{Function} & \cellcolor{OFMConventional}\textbf{OFM (pre-trained)} & \cellcolor{OFMOursHeader}\textbf{OFM} & \cellcolor{OFMConventional}\textbf{OFM (pre-trained)} & \cellcolor{OFMOursHeader}\textbf{OFM} & \cellcolor{OFMConventional}\textbf{OFM (pre-trained)} & \cellcolor{OFMOursHeader}\textbf{OFM} \\
\midrule
F1 & 2125.2\,(1.26e+03) & \textbf{2015.6}\,(7.72e+02) & 6719\,(2.45e+03) & \textbf{5760.4}\,(2.30e+03) & 17242\,(6.30e+03) & \textbf{6277.5}\,(2.69e+03) \\
F2 & 3398.4\,(1.46e+03) & \textbf{2848.9}\,(4.06e+02) & 452.84\,(9.13e+00) & \textbf{450.24}\,(5.15e+00) & 68794\,(1.14e+04) & \textbf{59726}\,(1.33e+04) \\
F3 & 800.49\,(3.18e+01) & \textbf{734.67}\,(1.61e+01) & \textbf{600.08}\,(1.00e-01) & 600.23\,(2.52e-01) & 510.41\,(1.33e+01) & \textbf{494.46}\,(2.69e+01) \\
F4 & 1903.2\,(1.53e+00) & \textbf{1902.4}\,(5.86e-01) & 842.19\,(4.23e+01) & \textbf{818.11}\,(1.64e+01) & 575.01\,(6.73e+01) & \textbf{543.14}\,(1.03e+01) \\
F5 & 6.4417e+05\,(4.51e+05) & \textbf{1.3766e+05}\,(7.93e+04) & \textbf{900.37}\,(5.81e-01) & 902.11\,(7.91e+00) & \textbf{601.07}\,(1.54e+00) & 601.47\,(1.62e+00) \\
F6 & \textbf{1893.4}\,(1.69e+02) & 1918.6\,(2.00e+02) & 5138.6\,(2.04e+03) & \textbf{4003.6}\,(1.92e+03) & 903.35\,(1.13e+01) & \textbf{789.68}\,(6.90e+01) \\
\bottomrule
\end{tabular}
\end{adjustbox}
\end{minipage}\par

%% file: tables/experiments_highdim.tex
\noindent\begin{minipage}{\linewidth}
\centering
\captionsetup{hypcap=false}
\captionof{table}{BBOB results at \(D=500\).}\label{tab:highdim_bbob_d500}
\scriptsize
\setlength{\tabcolsep}{1.15pt}
\setlength{\extrarowheight}{0.5pt}
\arrayrulecolor{OFMRule}
\begin{adjustbox}{max width=\linewidth}
\begin{tabular}{lcccccccccccccccc>{\columncolor{OFMOursBody}}c}
\toprule
Function & \cellcolor{OFMConventional}\textbf{SAHLPSO} & \cellcolor{OFMConventional}\textbf{MRPSO} & \cellcolor{OFMConventional}\textbf{MDG} & \cellcolor{OFMConventional}\textbf{RMPSO} & \cellcolor{OFMConventional}\textbf{CBCCO} & \cellcolor{OFMConventional}\textbf{LSMDE} & \cellcolor{OFMConventional}\textbf{SL-PSO-GS} & \cellcolor{OFMConventional}\textbf{sDMS-PSO} & \cellcolor{OFMMetaBBO}\textbf{GLEET} & \cellcolor{OFMMetaBBO}\textbf{DesignX} & \cellcolor{OFMMetaBBO}\textbf{LGA} & \cellcolor{OFMMetaBBO}\textbf{LDE} & \cellcolor{OFMMetaBBO}\textbf{RLEPSO} & \cellcolor{OFMPretrained}\textbf{POM} & \cellcolor{OFMPretrained}\textbf{EvoTF} & \cellcolor{OFMPretrained}\textbf{MetaDistill} & \cellcolor{OFMOursHeader}\textbf{OFM} \\
\midrule
F1 & \shortstack{3.14e+03\\(1.14e+02)} & \shortstack{2.07e+02\\(1.24e+01)} & \shortstack{1.60e+03\\(7.48e+01)} & \shortstack{4.83e+02\\(4.46e+01)} & \shortstack{1.61e+04\\(0.00e+00)} & \shortstack{\textbf{7.95e+01}\\(1.47e-03)} & \shortstack{5.44e+02\\(4.33e+01)} & \shortstack{2.22e+03\\(7.35e+01)} & \shortstack{6.18e+02\\(2.13e+01)} & \shortstack{1.60e+03\\(5.37e+02)} & \shortstack{4.60e+03\\(5.54e+02)} & \shortstack{4.47e+02\\(3.10e+01)} & \shortstack{3.08e+02\\(1.78e+01)} & \shortstack{1.27e+03\\(6.54e+01)} & \shortstack{1.54e+03\\(9.36e+01)} & \shortstack{2.56e+03\\(1.11e+01)} & \shortstack{8.15e+01\\(1.35e-01)} \\
\bottomrule
\end{tabular}
\end{adjustbox}
\end{minipage}\par

\medskip
\noindent\begin{minipage}{\linewidth}
\centering
\captionsetup{hypcap=false}
\captionof{table}{BBOB results at \(D=1000\).}\label{tab:highdim_bbob_d1000}
\scriptsize
\setlength{\tabcolsep}{1.15pt}
\setlength{\extrarowheight}{0.5pt}
\arrayrulecolor{OFMRule}
\begin{adjustbox}{max width=\linewidth}
\begin{tabular}{lcccccccccccccccc>{\columncolor{OFMOursBody}}c}
\toprule
Function & \cellcolor{OFMConventional}\textbf{SAHLPSO} & \cellcolor{OFMConventional}\textbf{MRPSO} & \cellcolor{OFMConventional}\textbf{MDG} & \cellcolor{OFMConventional}\textbf{RMPSO} & \cellcolor{OFMConventional}\textbf{CBCCO} & \cellcolor{OFMConventional}\textbf{LSMDE} & \cellcolor{OFMConventional}\textbf{SL-PSO-GS} & \cellcolor{OFMConventional}\textbf{sDMS-PSO} & \cellcolor{OFMMetaBBO}\textbf{GLEET} & \cellcolor{OFMMetaBBO}\textbf{DesignX} & \cellcolor{OFMMetaBBO}\textbf{LGA} & \cellcolor{OFMMetaBBO}\textbf{LDE} & \cellcolor{OFMMetaBBO}\textbf{RLEPSO} & \cellcolor{OFMPretrained}\textbf{POM} & \cellcolor{OFMPretrained}\textbf{EvoTF} & \cellcolor{OFMPretrained}\textbf{MetaDistill} & \cellcolor{OFMOursHeader}\textbf{OFM} \\
\midrule
F1 & \shortstack{6.67e+03\\(2.75e+02)} & \shortstack{3.93e+02\\(2.42e+01)} & \shortstack{3.02e+03\\(8.57e+01)} & \shortstack{2.24e+03\\(1.31e+02)} & \shortstack{3.09e+04\\(0.00e+00)} & \shortstack{\textbf{7.95e+01}\\(2.77e-05)} & \shortstack{2.27e+03\\(1.42e+02)} & \shortstack{4.68e+03\\(2.77e+02)} & \shortstack{1.62e+03\\(5.68e+01)} & \shortstack{3.28e+03\\(1.51e+03)} & \shortstack{9.79e+03\\(8.70e+02)} & \shortstack{1.17e+03\\(5.90e+01)} & \shortstack{5.88e+02\\(3.19e+01)} & \shortstack{2.89e+03\\(1.07e+02)} & \shortstack{5.47e+03\\(2.30e+02)} & \shortstack{5.15e+03\\(1.16e+01)} & \shortstack{8.24e+01\\(1.39e-01)} \\
\bottomrule
\end{tabular}
\end{adjustbox}
\end{minipage}\par

\medskip
\noindent\begin{minipage}{\linewidth}
\centering
\captionsetup{hypcap=false}
\captionof{table}{BBOB results at \(D=5000\).}\label{tab:highdim_bbob_d5000}
\scriptsize
\setlength{\tabcolsep}{1.15pt}
\setlength{\extrarowheight}{0.5pt}
\arrayrulecolor{OFMRule}
\begin{adjustbox}{max width=\linewidth}
\begin{tabular}{lcccccccccccccccc>{\columncolor{OFMOursBody}}c}
\toprule
Function & \cellcolor{OFMConventional}\textbf{SAHLPSO} & \cellcolor{OFMConventional}\textbf{MRPSO} & \cellcolor{OFMConventional}\textbf{MDG} & \cellcolor{OFMConventional}\textbf{RMPSO} & \cellcolor{OFMConventional}\textbf{CBCCO} & \cellcolor{OFMConventional}\textbf{LSMDE} & \cellcolor{OFMConventional}\textbf{SL-PSO-GS} & \cellcolor{OFMConventional}\textbf{sDMS-PSO} & \cellcolor{OFMMetaBBO}\textbf{GLEET} & \cellcolor{OFMMetaBBO}\textbf{DesignX} & \cellcolor{OFMMetaBBO}\textbf{LGA} & \cellcolor{OFMMetaBBO}\textbf{LDE} & \cellcolor{OFMMetaBBO}\textbf{RLEPSO} & \cellcolor{OFMPretrained}\textbf{POM} & \cellcolor{OFMPretrained}\textbf{EvoTF} & \cellcolor{OFMPretrained}\textbf{MetaDistill} & \cellcolor{OFMOursHeader}\textbf{OFM} \\
\midrule
F1 & \shortstack{3.61e+04\\(9.91e+02)} & \shortstack{5.27e+03\\(1.81e+02)} & \shortstack{1.77e+04\\(4.05e+02)} & \shortstack{2.71e+04\\(3.86e+02)} & \shortstack{1.52e+05\\(0.00e+00)} & \shortstack{7.95e+01\\(9.86e-06)} & \shortstack{2.84e+04\\(6.20e+02)} & \shortstack{\textbf{7.95e+01}\\(1.10e-10)} & \shortstack{1.48e+04\\(2.94e+02)} & \shortstack{2.42e+04\\(4.94e+03)} & \shortstack{5.62e+04\\(1.90e+03)} & \shortstack{1.21e+04\\(1.81e+02)} & \shortstack{3.24e+03\\(9.23e+01)} & \shortstack{1.84e+04\\(1.86e+02)} & \shortstack{5.08e+04\\(7.64e+02)} & \shortstack{2.59e+04\\(1.29e+01)} & \shortstack{9.23e+01\\(2.32e-01)} \\
\bottomrule
\end{tabular}
\end{adjustbox}
\end{minipage}\par

\medskip
\noindent\begin{minipage}{\linewidth}
\centering
\captionsetup{hypcap=false}
\captionof{table}{CEC2013-LSGO results at \(D=905\) and \(D=1000\).}\label{tab:highdim_cec2013}
\scriptsize
\setlength{\tabcolsep}{1.15pt}
\setlength{\extrarowheight}{0.5pt}
\arrayrulecolor{OFMRule}
\begin{adjustbox}{max width=\linewidth}
\begin{tabular}{lccccccccccccccccc>{\columncolor{OFMOursBody}}c}
\toprule
Function & \(D\) & \cellcolor{OFMConventional}\textbf{SAHLPSO} & \cellcolor{OFMConventional}\textbf{MRPSO} & \cellcolor{OFMConventional}\textbf{MDG} & \cellcolor{OFMConventional}\textbf{RMPSO} & \cellcolor{OFMConventional}\textbf{CBCCO} & \cellcolor{OFMConventional}\textbf{LSMDE} & \cellcolor{OFMConventional}\textbf{SL-PSO-GS} & \cellcolor{OFMConventional}\textbf{sDMS-PSO} & \cellcolor{OFMMetaBBO}\textbf{GLEET} & \cellcolor{OFMMetaBBO}\textbf{DesignX} & \cellcolor{OFMMetaBBO}\textbf{LGA} & \cellcolor{OFMMetaBBO}\textbf{LDE} & \cellcolor{OFMMetaBBO}\textbf{RLEPSO} & \cellcolor{OFMPretrained}\textbf{POM} & \cellcolor{OFMPretrained}\textbf{EvoTF} & \cellcolor{OFMPretrained}\textbf{MetaDistill} & \cellcolor{OFMOursHeader}\textbf{OFM} \\
\midrule
F1 & 1000 & \shortstack{6.45e+10\\(3.40e+10)} & \shortstack{4.84e+08\\(5.91e+07)} & \shortstack{1.94e+10\\(1.54e+09)} & \shortstack{1.55e+10\\(1.73e+09)} & \shortstack{9.14e+11\\(0.00e+00)} & \shortstack{1.31e+11\\(8.77e+09)} & \shortstack{1.42e+10\\(1.18e+09)} & \shortstack{8.99e+10\\(1.75e+10)} & \shortstack{2.07e+10\\(3.47e+09)} & \shortstack{1.15e+11\\(1.15e+10)} & \shortstack{2.32e+11\\(8.62e+10)} & \shortstack{3.68e+09\\(3.91e+08)} & \shortstack{8.07e+09\\(1.88e+09)} & \shortstack{5.49e+10\\(4.62e+09)} & \shortstack{1.19e+11\\(1.06e+10)} & \shortstack{1.95e+11\\(2.45e+09)} & \shortstack{\textbf{1.60e+07}\\(1.32e+06)} \\
\bottomrule
\end{tabular}
\end{adjustbox}
\end{minipage}\par